\documentclass[10pt,a4paper,logo]{paper}

\usepackage[all]{hypcap}

\usepackage[authoryear, round]{natbib}

\usepackage{nicefrac}       % compact symbols for 1/2, etc.
\usepackage{multirow}
\usepackage{cleveref}
\usepackage{dsfont}
\usepackage{makecell}
\usepackage{subcaption}
\usepackage{bbm}
\usepackage{wrapfig}
\usepackage{mathtools,xparse}
\usepackage{array}
\usepackage{scalerel}
\usepackage{tablefootnote}
\usepackage{tocloft}
\usepackage{adjustbox}
\usepackage{setspace}
\usepackage[most,skins,theorems]{tcolorbox}
\usepackage{multicol}
\newtcolorbox{promptbox}{
  colback=gray!5,
  colframe=gray!70,
  boxrule=0.8pt,
  arc=2mm,
  left=10pt,
  right=10pt,
  top=10pt,
  bottom=10pt,
  width=\linewidth,
  fontupper=\ttfamily\footnotesize,
  enhanced,
}

\newboolean{showsection}
\setboolean{showsection}{true}
\makeatletter
\@namedef{ver@everyshi.sty}{}
\makeatother

\definecolor{custom_green}{rgb}{0.0, 0.5, 0.0}
\definecolor{custom_red}{rgb}{1.0, 0.01, 0.24}
\definecolor{custom_blue}{HTML}{C9DAF7}
\definecolor{custom_purple}{HTML}{D9D1E9}
\definecolor{title_blue}{HTML}{204899}
\definecolor{cite_blue}{HTML}{044dc1}
\definecolor{cite_purple}{HTML}{7406a7}

\usepackage{enumitem}
\usepackage{amsmath}
\usepackage{amssymb}
\usepackage{amsthm}
\definecolor{text_green}{HTML}{3EA56E}
\definecolor{dark_green}{HTML}{2F8354}
\definecolor{dark_red}{HTML}{BC4038}
\usepackage{booktabs}
\usepackage{graphicx}
\newcommand{\method}{HPRM}
\usepackage{tabularx}
\newcolumntype{Y}{>{\centering\arraybackslash}X}
\usepackage{tikz}
\newcommand{\circled}[1]{\tikz[baseline=(char.base)]{\node[shape=circle,draw,inner sep=0.5pt] (char) {\footnotesize #1};}}
\usepackage{xcolor}
\newtcolorbox{takeawaybox}{
    enhanced,
    breakable,
    colback=text_green!5,
    colframe=dark_green,
    boxrule=0.6pt,
    arc=2mm,
    left=3mm,
    right=3mm,
    top=2mm,
    bottom=2mm,
    before skip=8pt,
    after skip=8pt
}
\usepackage{fvextra}
\usepackage{fancyvrb}
\usepackage{float}
\usepackage{fontawesome5}
\hypersetup{
    colorlinks = true,
    citecolor = dark_green,
    linkcolor = dark_green,
    urlcolor = dark_green,
}

\definecolor{blanchedalmond}{rgb}{1.0, 0.92, 0.8}
\definecolor{carmine}{rgb}{0.59, 0.0, 0.09}
\definecolor{lightblue}{rgb}{0.22,0.45,0.70}%

\newtheorem{theorem}{Theorem}[section]

\newtheorem{proposition}[theorem]{Proposition}

\renewcommand{\mathbf}{\boldsymbol}

\makeatletter
\def\Ddots{\mathinner{\mkern1mu\raise\p@
\vbox{\kern7\p@\hbox{.}}\mkern2mu
\raise4\p@\hbox{.}\mkern2mu\raise7\p@\hbox{.}\mkern1mu}}
\makeatother

\numberwithin{equation}{section}

\definecolor{amaranth}{rgb}{0.9, 0.17, 0.31}
\definecolor{antiquebrass}{rgb}{0.8, 0.58, 0.46}
\definecolor{antiquefuchsia}{rgb}{0.57, 0.36, 0.51}
\definecolor{chromeyellow}{rgb}{0.31, 0.47, 0.26}

\newcommand{\1}{\mathds 1}

\usepackage{amsmath,amsfonts,bm}

\def\eqref#1{equation~\ref{#1}}
\def\1{\bm{1}}

\DeclareMathAlphabet{\mathsfit}{\encodingdefault}{\sfdefault}{m}{sl}
\SetMathAlphabet{\mathsfit}{bold}{\encodingdefault}{\sfdefault}{bx}{n}

\makeatletter
\def\mathcolor#1#{\@mathcolor{#1}}
\def\@mathcolor#1#2#3{%
  \protect\leavevmode
  \begingroup
    \color#1{#2}#3%
  \endgroup
}
\makeatother

\Crefformat{equation}{#2Eq.\;(#1)#3}
\Crefformat{figure}{#2Figure #1#3}
\Crefformat{assumption}{#2Assumption #1#3}
\Crefname{assumption}{Assumption}{Assumptions}

\usepackage{crossreftools}
\makeatletter
\renewcommand\footnoterule{%
  \kern 15\p@
  \hrule \@width 2in \kern 2.6\p@
  \vspace{4pt}
}
\makeatother
\let\cite\citep

\title{Hindsight Process Reward Modeling for Reinforcement Learning of Multi-turn LLM Agents}

\reportnumber{}

\author[1,2*]{Woogyeol Jin\kern0.5pt}
\author[1]{Juyong Lee\kern0.5pt}
\author[2]{Zhiyuan He\kern0.5pt}
\author[2]{Yuqing Yang\kern0.5pt}
\author[1]{Kimin Lee\kern0.5pt}

\affil[1]{KAIST}
\affil[2]{Microsoft Research\protect\newline
{\footnotesize\textsuperscript{*}Work done during an internship at Microsoft Research.}}

\correspondingauthor{%
Correspondence to: \email{wlsdnruf2@kaist.ac.kr}, \email{kiminlee@kaist.ac.kr}.%
\hfill
\href{https://github.com/WLS04/HPRM}{%
\textcolor{black}{\faGithub}\hspace{4pt}%
\texttt{\upshape github.com/WLS04/HPRM}}%
}

\begin{document}

\begin{abstract}
Process reward models (PRMs) are commonly employed to provide step-level rewards for training multi-turn LLM agents with reinforcement learning (RL). 
In this work, we show that process rewards are more effective for RL when labeled in hindsight by observing the full trajectory, including how it unfolds after the current step. 
However, prior PRM approaches observe only part of the trajectory or read it in the reverse direction, creating a mismatch between how the trajectory is observed when assigning labels and how the PRM reads it, which makes it hard to leverage such labels effectively. 
To address this, we propose the Hindsight Process Reward Model (\method), which resolves this mismatch efficiently by letting the scoring token at each step read the entire trajectory as the labeler does within a single forward pass via a modified attention mask. 
Across various agentic domains and model backbones, \method~improves label prediction over other PRM approaches, provides a more effective reward signal for RL, and is more robust to reward overoptimization.
\end{abstract}
\maketitle
\section{Introduction}
\vspace{-5pt}
\textcolor{black}{
Reinforcement learning (RL) has recently become a central approach to large language model (LLM) post-training, typically driven by verifiable rewards or reward model scores based on the final outcome~\cite{ouyang2022training, shao2024deepseekmath}.
In agentic tasks involving long multi-turn interactions, however, outcome-level rewards often struggle to distinguish the contribution of responses in different turns, as they provide a single reward for the entire trajectory~\cite{zhang2026reasoning}. 
To address this, a process reward model (PRM) that assigns rewards to each interaction step has been widely adopted~\cite{lightman2024let, chae2026web}.}

\begin{figure}[t]
    \centering
    \begin{subfigure}[b]{0.48\columnwidth}
        \centering
        \includegraphics[width=\linewidth]{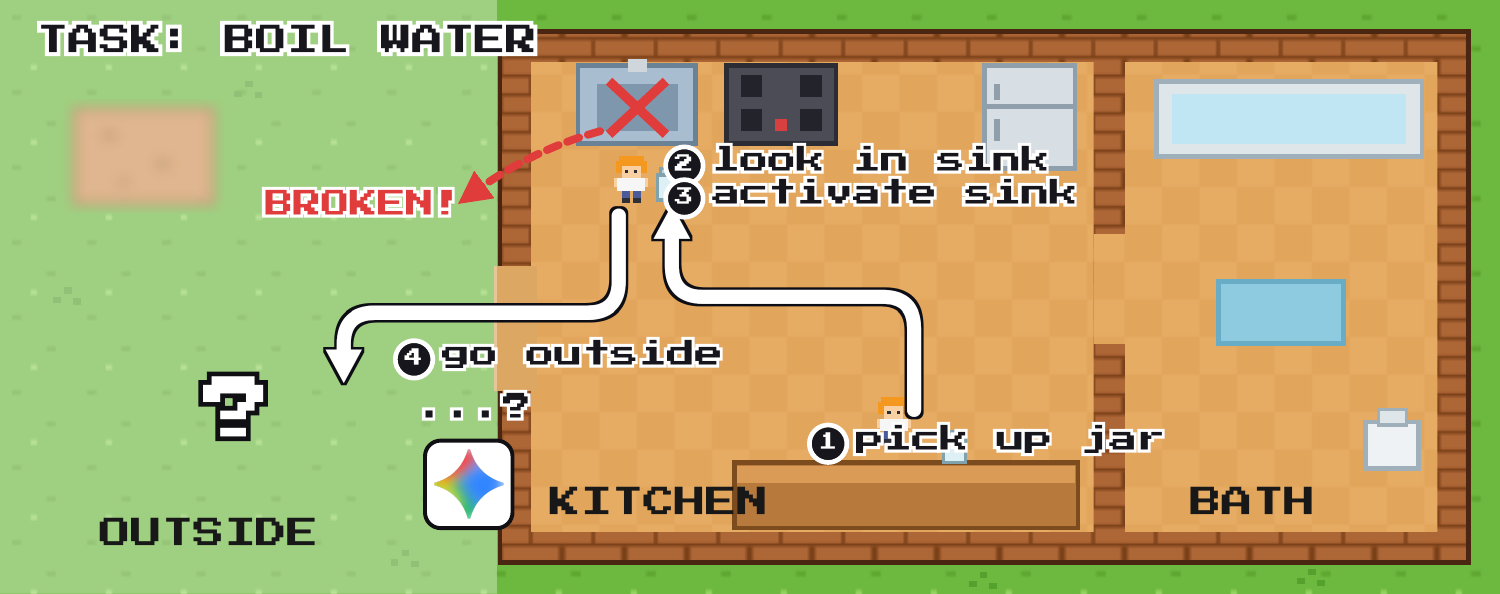}
        \caption{Observation up to the current step: \circled{4} go outside.}
        \label{fig:example_causal}
    \end{subfigure}
    \hfill
    \begin{subfigure}[b]{0.48\columnwidth}
        \centering
        \includegraphics[width=\linewidth]{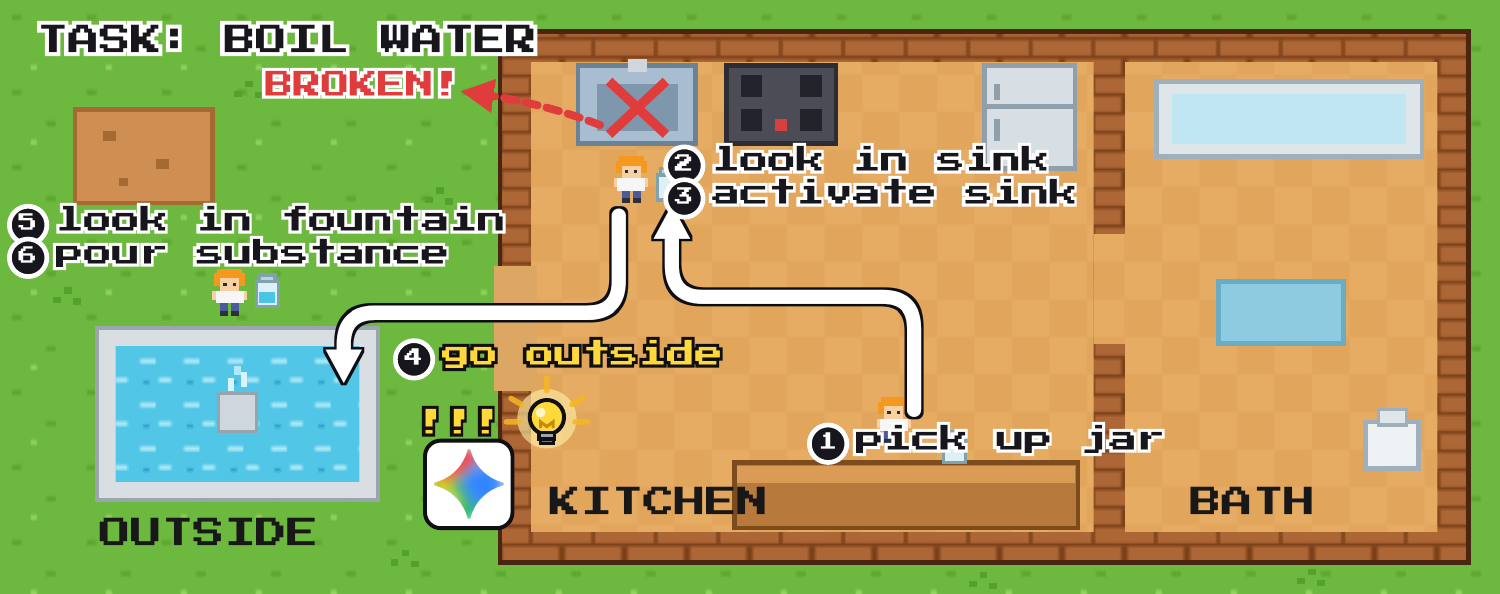}
        \caption{Observation when future steps are revealed.}
        \label{fig:example_hind}
    \end{subfigure}
    \caption{Labeler's observation when causal and hindsight process rewards are assigned. (a) The causal process reward is assigned from the context up to the current step, where moving outside appears ineffective. (b) The hindsight process reward is assigned from the full trajectory, which reveals that the move leads to obtaining water.}
    \label{fig:example}
\end{figure}

\textcolor{black}{
Prior work has used LLM-based judges to label process rewards, either from the context up to the current step, which we refer to as the \emph{causal process reward}~\cite{goldie2025synthetic, zhang2026cm2}, or by observing how the entire trajectory unfolds, which we refer to as the \emph{hindsight process reward}~\cite{zhang2026criticsearch, tan2025process}. The latter can be particularly useful in multi-turn agentic tasks, where later interactions with the environment help reveal how an earlier action contributes to task progress.
For example, the action of going outside in \autoref{fig:example} seems unhelpful for finding water and boiling it.
However, after the subsequent steps show that the agent obtains water outside, this action turns out to be a key step for solving the task.
To test this intuition, we compare the hindsight and causal process rewards as reward signals for RL, using a labeler (Gemini-3.5-Flash) to assign rewards at each step during training.
We show that the hindsight process reward provides more effective supervision (\autoref{sec:supervision}), and thus serves as a better label for training a PRM.}

\textcolor{black}{
However, training prior PRM architectures on such hindsight process reward labels creates a mismatch between how the labels are assigned by the labeler and how the PRM reads the trajectory to predict them.
Specifically, an LLM-based PRM is typically built on an autoregressive model with causal masking and predicts the label of each step from the prefix up to that step, which we refer to as the \emph{causal PRM}~\cite{lightman2024let, chae2026web}. 
This differs from the full trajectory the labeler observed when assigning the label, causing a structural mismatch that we characterize in \autoref{sec:information_mismatch}. 
While recent approaches, such as BiPRM~\cite{zhang2026bidirectional}, propose to leverage future context, they read the reversed trajectory through a separate additional stream instead of following the original sequence observed by the labeler.}
%In both cases, the PRM does not read the trajectory as the labeler did, and thus cannot fully leverage the hindsight information in the labels.

\textcolor{black}{
We therefore propose the Hindsight Process Reward Model (\method), which aligns how the model reads the trajectory with how the labeler assigns rewards.
\method~inserts two scoring tokens at each step, one attending to the preceding context and the other to the future context in the original order (i.e., the order in which the trajectory unfolds) via a modified attention mask, and uses their representations to predict the step's label. With this design, \method~computes the rewards of all steps within a single stream in one forward pass.}

\textcolor{black}{
By resolving this mismatch, \method~achieves a higher label prediction F1 score on average compared to existing PRM training approaches on ALFWorld~\cite{shridhar2020alfworld}, ScienceWorld~\cite{wang2022scienceworld}, and Endless-Terminal~\cite{gandhi2026endless}, while using only half the computation of BiPRM. Furthermore, the policy trained with rewards provided by \method~achieves an average success rate improvement of $11.7$ percentage points over sparse rewards and $2.6$ percentage points over BiPRM, the strongest baseline.
Beyond improving policy performance, we find that \method~maintains better agreement with the labeler as the policy evolves during RL training, whereas Causal PRM becomes increasingly unreliable.}
\vspace{-10pt}

\section{Preliminary}
\vspace{-5pt}
\subsection{Problem setup}
\vspace{-5pt}
We consider an LLM agent solving tasks by interacting with an environment over multiple steps. 
The agent is represented by a policy $\pi_\theta$ with an LLM parameterized by $\theta$. 
At each timestep $t$, the agent generates a textual action $a_t$ based on a given task $x$, the current observation $o_t$, and the interaction history $z_{<t}$, where $z_t = (o_t, a_t)$ denotes an interaction step. 
This interaction over $T$ steps results in a trajectory $\tau = (x, z_1, \ldots, z_T)$.
In our setting, the outcome reward $R(\tau)$ is provided at the end of the interaction to train the agent with reinforcement learning, as in a typical LLM agent setup~\cite{feng2026group, wei2025reinforcing}. 
The objective of reinforcement learning is to maximize the expected outcome reward, $\max_\theta \, \mathbb{E}_{\tau \sim \pi_\theta} [R(\tau)]$.
\vspace{-8pt}
\subsection{Process reward model}\label{sec:pre_prm}
\vspace{-5pt}
To train LLMs with RL, process reward models (PRMs) are commonly employed in settings with sparse outcome rewards, including mathematical reasoning~\cite{lightman2024let} and LLM agents~\cite{chae2026web,xi2026agentprm}. 
To address the sparsity, a PRM $f_\phi$ provides a process reward for each step $z_t$, helping distinguish the individual contributions. 
PRMs are typically built upon an autoregressive language model, and trained by minimizing the cross-entropy loss using reward labels: 
\begin{equation}\label{eq:prm_loss}
\mathcal{L}_{\mathrm{PRM}} = -\sum_{t=1}^{T} \log f_\phi\big(r_t \mid x, z_{\le t}\big),
\end{equation}
where $r_t$ is the process reward label and $f_\phi(\cdot \mid x, z_{\le t})$ is the reward distribution predicted at step $t$. 
We refer to the conventional PRM using an autoregressive language model with causal masking as \emph{causal PRM}.
\vspace{-8pt}
\subsection{Group reward-decoupled normalization policy optimization}
\vspace{-5pt}
When employing multiple rewards, applying group-based RL methods such as GRPO to the summed rewards is problematic. This causes distinct reward combinations to collapse into identical advantage values, reducing the resolution of the training signal.
Group reward-decoupled normalization policy optimization (GDPO;~\citealp{liu2026gdpo}) addresses this problem by normalizing each reward independently within the group before aggregation. 
For $G$ rollouts sampled for a task $x$, the advantage is computed using the $j$-th reward $r^{(j)}_i$ of rollout $i$ as:
\begin{equation}\label{eq:gdpo}
A_i = \sum_{j} w_j\ \Biggl( \frac{r^{(j)}_i - \mathrm{mean}\big(\{r^{(j)}_g\}_{g=1}^{G}\big)}{\mathrm{std}\big(\{r^{(j)}_g\}_{g=1}^{G}\big)} \Biggr),
\end{equation}
where $w_j$ is the weight of each reward.
In this paper, we employ GDPO for agent training, using the outcome reward and the process reward predicted by the PRM.

\section{Supervision with Hindsight Process Reward}
To provide useful supervision for LLM agents, the process reward should reflect the contribution of each step. 
To examine how one can better achieve this, we describe two ways of assigning process rewards and illustrate them with an exemplary scenario in \S\ref{sec:rewarding}. 
Then, we empirically compare these strategies within online RL in \S\ref{sec:supervision}. 
\vspace{-8pt}
\subsection{Hindsight process reward}\label{sec:rewarding}
\vspace{-5pt}
Consider a labeler who assigns two types of process rewards by judging the contribution of each step:
\begin{itemize}[leftmargin=1.0em, itemsep=0.5em, topsep=1pt]
    \item \textbf{Causal process reward} is assigned to each step given the context up to the target step $t$: $(x, z_1, \ldots, z_t)$~\cite{goldie2025synthetic, zhang2026cm2}. 
    \item \textbf{Hindsight process reward} is assigned to each step given the full trajectory $\tau$, including the future context after the target step~\cite{zhang2026criticsearch, tan2025process}.
\end{itemize}
To illustrate, we provide an exemplary trajectory in \autoref{fig:example}, where the given task is \textit{Boiling water} sampled from ScienceWorld~\cite{wang2022scienceworld}. 
Here, an agent prepares to boil water in the kitchen, but finds the sink broken. The agent then leaves the kitchen and moves outside. 
With the causal process reward, the labeler may find this move ineffective or even detrimental, because the outcome of moving outside is unknown while the agent is away from the kitchen (\autoref{fig:example_causal}).
%For causal reward, the effect of this move may seem ineffective or even detrimental, because the outcome of moving outside is unknown while the agent is away from the kitchen (\autoref{fig:example_causal}). 
However, when assigning the hindsight process reward, the labeler can recognize this move as effective. This is because the future context reveals that the agent finds the fountain outside and obtains water to boil (\autoref{fig:example_hind}). This motivates the use of hindsight process rewards to better capture the contribution of each step.
\vspace{-8pt}
\subsection{Efficacy of hindsight process reward}\label{sec:supervision}
\vspace{-5pt}
\begin{wrapfigure}[16]{r}{0.48\columnwidth}
  \vspace{-15pt}
  \centering
  \includegraphics[width=\linewidth]{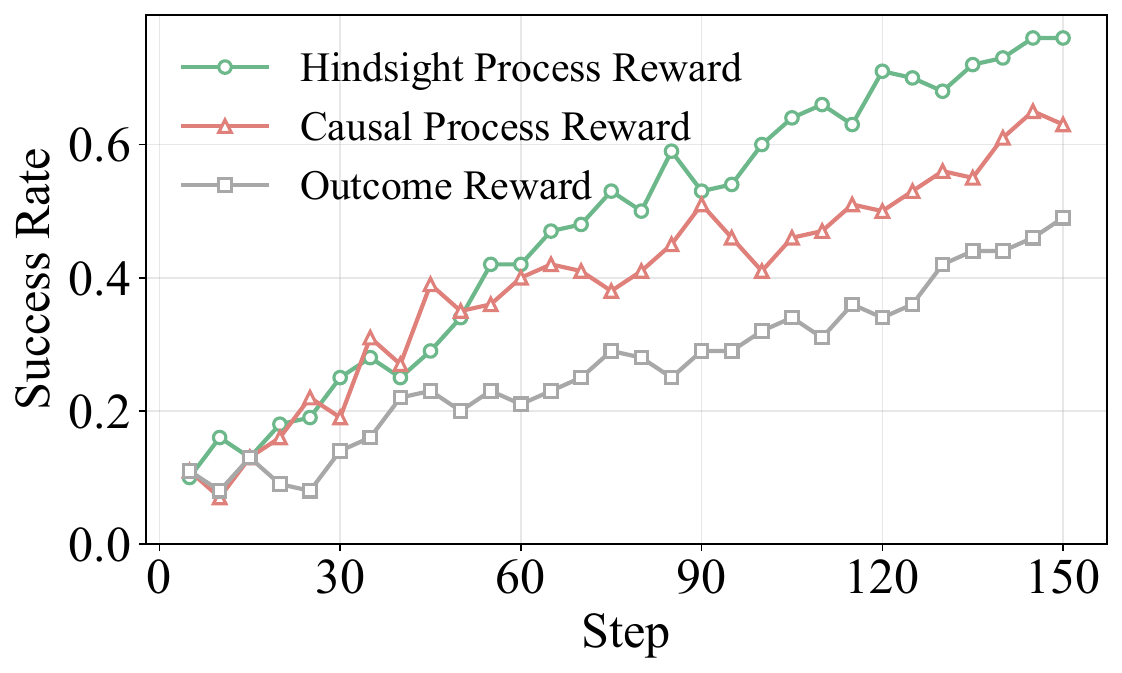}
  \caption{Test success rate over RL training on the ALFWorld train set with Qwen3-1.7B as the policy. Hindsight process reward is more sample efficient and reaches a higher final success rate.}
  \label{fig:labeling_method}
  \vspace{-5pt}
\end{wrapfigure}

Motivated by the earlier example, we empirically validate the benefit of hindsight process reward over causal process reward. 
We train LLM agents with online RL using causal or hindsight process rewards, which are combined with the outcome reward as shown in \autoref{eq:gdpo}. 
We use Gemini-3.5-Flash~\cite{google2026gemini35} as a labeler to score the contribution of each step as a process reward of +1 (Good), 0 (Neutral), or -1 (Bad), as in previous approaches (\citealp{lightman2024let}; see \S\ref{sec:exp_RL} for the RL setup and Appendix~\ref{app:exp_detail} for the labeling prompt). 

\autoref{fig:labeling_method} shows the success rate on the test set over RL training on the ALFWorld~\cite{shridhar2020alfworld} train set with Qwen3-1.7B as the policy. Both methods using process rewards show improved performance over the baseline using sparse outcome reward only. Furthermore, the hindsight process reward is more sample efficient and reaches a higher final success rate than both baselines. 
This confirms that hindsight process reward provides more effective supervision. 
Also, we note that the hindsight process reward can be obtained without additional overhead, because both process reward labeling and reward assignment in RL happen after the trajectories are sampled.
\vspace{-8pt}
\section{Hindsight Process Reward Modeling}
\textcolor{black}{
In \S\ref{sec:supervision}, we showed that the hindsight process reward provides better supervision for RL. 
Our next step is to train a PRM on the annotated labels following the common practice~\cite{lightman2024let, chae2026web}, so that such rewards can be provided without repeatedly querying the labeler during RL, which incurs substantial cost and latency. 
In this section, we study how to train a PRM that fully leverages such hindsight labels by first analyzing what context a PRM should condition on to learn these labels effectively (\S\ref{sec:information_mismatch}), and then designing \method~based on this analysis (\S\ref{sec:architecture}).} 
\subsection{Analyzing achievable loss of a PRM under different conditioning contexts}\label{sec:information_mismatch}
\paragraph{Problem setup.}
For a fixed timestep $t$, let $\mathcal D_t$ denote a distribution over annotated pairs $(\tau, r_t)$, where $\tau = (x, z_1, \ldots, z_T)$ is an agent trajectory, $x$ is the task instruction, and $r_t \in \mathcal R$ is the \emph{hindsight} process reward label assigned to step $t$ by the labeler.
The causal PRM $f_{C_t}$ (\S\ref{sec:pre_prm}) observes the causal context $C_t = (x, z_{\le t})$ up to step $t$, while the hindsight PRM $f_\tau$ observes the entire trajectory $\tau = (C_t, F_t)$, where $F_t = z_{>t}$ is the future context. Both PRMs are trained to predict the label by minimizing the cross-entropy loss. 
Accordingly, the target posterior that each PRM approximates through training is the conditional label distribution over $\mathcal{R}$:
\begin{equation}
p_{C_t} := \mathbb{P}_{\mathcal D_t}(r_t \mid C_t),
\qquad
p_\tau := \mathbb{P}_{\mathcal D_t}(r_t \mid \tau).
\end{equation}

\paragraph{Loss gap over different contexts.}
The minimum expected loss over a PRM $f_W=f(\cdot \mid W) \in \Delta(\mathcal{R})$, with conditioning context $W \in \{C_t, \tau\}$ and corresponding target $p_W$, is
\begin{equation}
\label{eq:floor}
\begin{aligned}
L_W
&= \min_f \;
\mathbb{E}_{(\tau,r_t)\sim\mathcal D_t}
\big[-\log f(r_t \mid W)\big] \\
&= \mathbb{E}_{(\tau,r_t)\sim\mathcal D_t}
\big[H(p_W)\big],
\end{aligned}
\end{equation}
and is attained at $f_W = p_W$. The proof is deferred to~\autoref{app:proof}. \autoref{eq:floor} shows that the minimum expected loss of a PRM is determined by its conditioning context. 
We denote the loss floors in the causal and hindsight settings by $L_{C_t}$ and $L_{\tau}$.
The following proposition characterizes the gap between these two loss floors in terms of their corresponding target posteriors.

\begin{proposition}\label{prop:gap}
The gap between the two minimum losses is
\begin{equation}
L_{C_t} - L_\tau
=
\mathbb{E}_{(\tau,r_t)\sim\mathcal D_t}
\big[
\mathrm{KL}(p_\tau \,\|\, p_{C_t})
\big]
\ge 0,
\end{equation}
with equality iff $r_t \perp F_t \mid C_t$.
\end{proposition}
The proof is deferred to~\autoref{app:proof}. Proposition~\ref{prop:gap} shows that the difference between the two loss floors equals the average shift of the label posterior from $p_{C_t}$ to $p_\tau$ after observing the future. When the future provides additional information about the label (i.e., the hindsight process reward label), this shift appears as a positive loss gap, and a PRM targeting $p_\tau$ achieves a lower minimum cross-entropy loss than one targeting $p_{C_t}$.
In other words, the effective target posterior for hindsight process reward labels is $p_\tau$. However, the target of a causal PRM is $p_{C_t}$, not $p_\tau$. Therefore, fully leveraging the supervision from hindsight process reward labels requires a PRM that targets $p_\tau$ by observing the full trajectory. We further verify that this theoretical relationship aligns with the empirical results in \autoref{app:loss_verification}.

\begin{takeawaybox}
\textbf{Takeaway.}
Fully leveraging hindsight process reward labels requires a PRM that conditions on the full trajectory.
\end{takeawaybox}
\vspace{-8pt}
\begin{figure*}[ht!]
    \centering
    \begin{subfigure}[b]{0.67\textwidth}
        \centering
        \includegraphics[width=\linewidth]{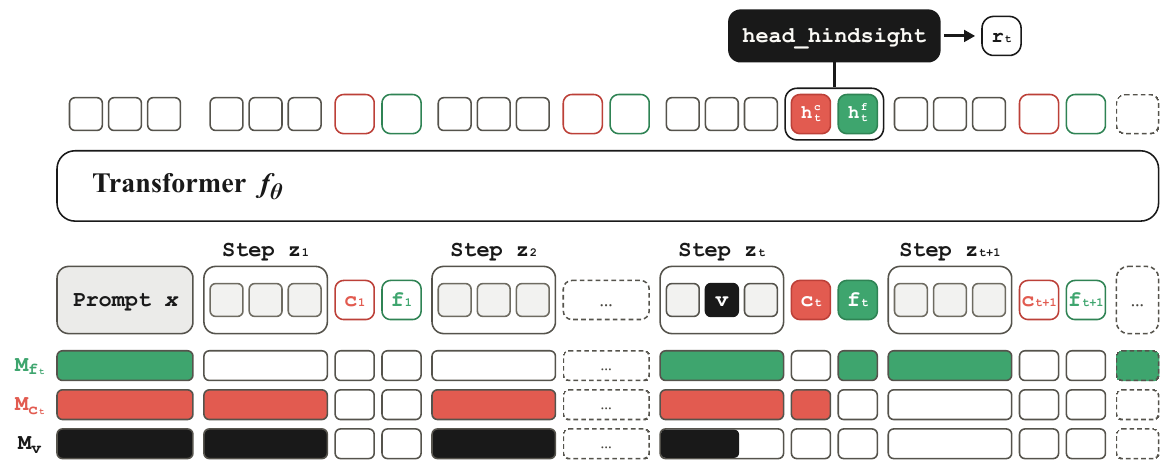}
        \caption{Computation of $r_t$ for step $z_t$. $M_{c_t}$ and $M_{f_t}$ denote the attention masks of the scoring tokens $c_t$ and $f_t$, and $M_v$ denotes the attention mask of a content token $v$.}
        \label{fig:arch}
    \end{subfigure}
    \begin{subfigure}[b]{0.32\textwidth}
        \centering
        \includegraphics[width=\linewidth]{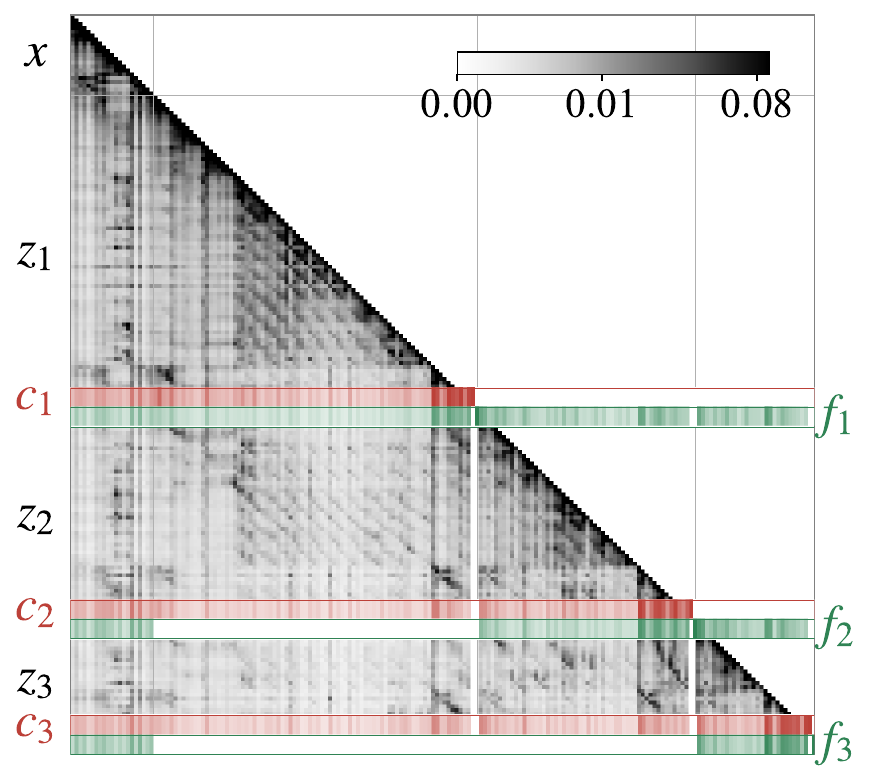}
        \caption{Attention map of a trained \method.}
        \label{fig:attention}
    \end{subfigure}
    \caption{Overview of \method. (a) Two scoring tokens are inserted after each step: the \textcolor{dark_red}{causal scoring token $c_t$} with the attention mask $M_{c_t}$ attends to the causal context, while the \textcolor{dark_green}{future scoring token $f_t$} with $M_{f_t}$ attends to the task instruction, the current step, and the future. A content token $v$ within each step follows the standard causal mask $M_v$. To keep the two views separate, scoring tokens are not attended to by other tokens. The hindsight head predicts the label $r_t$ from the hidden states of the two tokens. (b) Attention map of a trained \method~up to step 3.}
    \label{fig:main}
\end{figure*}

\subsection{Hindsight process reward model}\label{sec:architecture}
The preceding analysis reveals that a causal PRM cannot fully exploit hindsight supervision due to the structural mismatch between the label and the model prediction.
To address this, we propose the Hindsight Process Reward Model (\method). 
\vspace{-8pt}
\paragraph{Architecture.}
\method~is designed to score each intermediate step by observing the full trajectory, unlike the conventional causal PRM that predicts the label from the causal context. To achieve this, \method~selectively modifies the attention mask. Specifically, as shown in \autoref{fig:arch}, two scoring tokens are inserted after each step $z_t$: a \textcolor{dark_red}{causal scoring token $c_t$} with the attention mask $M_{c_t}$, and a \textcolor{dark_green}{future scoring token $f_t$} with $M_{f_t}$. The causal scoring token attends to the causal context $C_t$, while the future scoring token directly attends to the task instruction $x$, the current step $z_t$, and the future $F_t$. Other content tokens within each step follow the standard causal mask $M_v$. In addition, to keep the information of the two views separate, scoring tokens are not directly attended to by other tokens. The reward label of each step is predicted by concatenating the hidden states of the two scoring tokens: the hindsight head (a linear layer) takes $[h^c_t\,;\,h^f_t]$ as input and outputs the label distribution of that step. Under this design, the trajectory is processed within a single stream in the order its steps were taken, and the scores of both views for all steps are computed in a single forward pass. \autoref{fig:attention} also visualizes the attention map of a trained \method~up to step 3, where each $c_t$ attends to the causal context and each $f_t$ attends to the task instruction $x$, current step, and the future. 
\vspace{-10pt}
\paragraph{Training objective.}
The objective of \method~consists of cross-entropy losses $L$ for three linear heads:
\begin{equation*}
\mathcal{L} = L\big(r_t,\, \hat{r}^{\mathrm{hind}}_t\big) + \lambda \Big( L\big(r_t,\, \hat{r}^{c}_t\big) + L\big(r_t,\, \hat{r}^{f}_t\big) \Big),
\end{equation*}
where $\hat{r}^{\mathrm{hind}}_t$ is the prediction of the hindsight head, $\hat{r}^{c}_t$ and $\hat{r}^{f}_t$ are those of the causal and future heads that take only $h^c_t$ and $h^f_t$ as input, and $\lambda$ is the weight of the auxiliary losses. 
These auxiliary losses optimize each view separately, so that each scoring token forms a representation that predicts the label from its own view. At deployment, the predicted label of the hindsight head is used as the process reward.
\vspace{-8pt}
\section{Experiments}
We address the following research questions:
\begin{enumerate}[leftmargin=3.0em, itemsep=0.5em, topsep=1pt]
  \item[\textcolor{text_green}{\textbf{RQ1:}}] Does \method~learn hindsight process reward labels more effectively than other designs? (\S\ref{sec:exp_label_prediction})
  \item[\textcolor{text_green}{\textbf{RQ2:}}] Does \method~provide a more effective reward signal for agents in RL? (\S\ref{sec:exp_RL})
  \item[\textcolor{text_green}{\textbf{RQ3:}}] Is \method~more robust to reward overoptimization than the causal PRM? (\S\ref{sec:robustness})
\end{enumerate}
\vspace{-8pt}
\subsection{Dataset configuration}\label{sec:dataset}
\vspace{-5pt}
Throughout the experiments, we train PRMs and use the trained PRMs for training LLM agents with RL. 
To train both PRMs and agents, we construct datasets using three benchmarks described below.
\vspace{-12pt}
\paragraph{Benchmarks.}
We use three agentic benchmarks: 
\begin{itemize}[leftmargin=1.0em, itemsep=0.5em, topsep=1pt]
    \item ALFWorld~\cite{shridhar2020alfworld}: a text-based environment for assessing LLM agents on household tasks requiring multi-step reasoning. 
    \item ScienceWorld~\cite{wang2022scienceworld}: a text-based environment with scientific experimentation tasks.
    \item Endless-Terminal~\cite{gandhi2026endless}: a benchmark where the agent solves tasks by generating and executing commands in a command-line interface environment.
\end{itemize}
\vspace{-12pt}
\paragraph{Dataset construction.}
For each benchmark, we divide the training set into a PRM subset and an RL subset, each of which is further split into a training set and a validation set for hyperparameter selection. 
Further details are provided in Appendix~\ref{app:data_split}.
For each task in the PRM training set, we sample 8 trajectories with an initial policy (e.g., Qwen3-4B) and 8 with an expert model (e.g., Gemini-3.5-Flash), and the Gemini-3.5-Flash labeler assigns a hindsight process reward label $r_t \in \{-1, 0, +1\}$ (Bad, Neutral, Good) to each step given the full trajectory.
Both the PRM and the RL-trained agent are evaluated on the test set of each benchmark.
The PRM test set is constructed from trajectories sampled on tasks in the benchmark test set and labeled in the same way as the PRM training set. The agent is evaluated by its success rate on the benchmark test set.
\vspace{-8pt}
\subsection{Label prediction performance of \method}\label{sec:exp_label_prediction}
\vspace{-5pt}
In this experiment, we show that \method~is more effective than other PRM designs.
We train PRMs with different designs. 
Then we compare the label prediction performance and computational costs of the trained PRMs. 
\vspace{-12pt}
\paragraph{Setup.}
We consider three different PRM designs: 
\begin{itemize}[leftmargin=1.0em, itemsep=0.5em, topsep=1pt]
    \item \textbf{\method} predicts the label of each step using the full trajectory $(C_t, F_t)$.
    \item \textbf{Causal PRM} predicts the label of each step from the causal context $C_t$.
    \item \textbf{BiPRM}~\cite{zhang2026bidirectional} fuses a future-aware stream constructed by reversing the trajectory with the original causal stream through a gating mechanism: one that reads the causal context up to the current step, and the other that reads the reversed trajectory up to the same step.
\end{itemize}
For the PRMs, we use three open-source backbones: Qwen2.5-1.5B-Instruct, Qwen3-1.7B, and Llama-3.2-3B-Instruct. 
We construct the training set using Qwen3-4B as the initial policy (see \S\ref{sec:dataset}).
All PRMs are trained with the three-class cross-entropy loss. 
\vspace{-12pt}
\paragraph{Evaluation.}
We evaluate the label prediction performance of each PRM with macro F1 and per-class F1, and measure the computational cost in average TFLOPs per trajectory for training and inference.
\begin{table}[t]
\centering
\caption{Macro F1 (\%) of each PRM across the three benchmarks and backbones. \method~shows improved performance compared to the other baselines. \textbf{Bold} indicates the best performance and \underline{underline} indicates the second best.}
\label{tab:prm_macro_f1}
\small
\begin{tabularx}{\columnwidth}{lYYY}
\toprule
 & \textbf{ALFWorld} & \textbf{ScienceWorld} & \textbf{Endless-Terminal} \\
\midrule
\multicolumn{4}{@{}l}{PRM Backbone: \textit{Qwen3-1.7B}} \\
\midrule
Causal PRM & 85.2 & 75.6 & 68.5 \\
BiPRM      & \textbf{93.1} & \underline{79.1} & \underline{71.4} \\
\rowcolor{text_green!20}
\method    & \underline{92.9} & \textbf{80.3} & \textbf{73.5} \\
\midrule
\multicolumn{4}{@{}l}{PRM Backbone: \textit{Qwen2.5-1.5B-Instruct}} \\
\midrule
Causal PRM & 86.8 & 76.2 & 67.6 \\
BiPRM      & \underline{93.1} & \underline{79.3} & \underline{70.0} \\
\rowcolor{text_green!20}
\method    & \textbf{93.2} & \textbf{80.1} & \textbf{71.1} \\
\midrule
\multicolumn{4}{@{}l}{PRM Backbone: \textit{Llama-3.2-3B-Instruct}} \\
\midrule
Causal PRM & 86.7 & 77.7 & 67.2 \\
BiPRM      & \underline{93.2} & \underline{79.6} & \underline{70.0} \\
\rowcolor{text_green!20}
\method    & \textbf{93.6} & \textbf{81.3} & \textbf{73.9} \\
\bottomrule
\end{tabularx}
\end{table}
\vspace{-12pt}
\paragraph{Results.}
\begin{wraptable}[9]{r}{0.48\columnwidth}
\vspace{-14pt}
\centering
\caption{Computational cost (TFLOPs per trajectory) of each PRM. \method~requires about half the computational cost of BiPRM. The PRM backbone is Qwen3-1.7B.}
\label{tab:flops}
\small
\begin{tabularx}{\linewidth}{lYY}
\toprule
 & \textbf{Train} & \textbf{Inference} \\
\midrule
Causal PRM & 10.11 & 2.53 \\
BiPRM      & 19.69 & 4.92 \\
\rowcolor{text_green!20}
\method    & 10.44 & 2.59 \\
\bottomrule
\end{tabularx}
\end{wraptable}

\textcolor{black}{
\autoref{tab:prm_macro_f1} shows the macro F1 of each PRM across the three benchmarks and backbones (see \autoref{app:per_class_f1} for per-class F1). 
On average, \method~improves macro F1 over the causal PRM by 7.0, 4.1, and 5.1 percentage points on ALFWorld, ScienceWorld, and Endless-Terminal, respectively, indicating that the future scoring token contributes to label prediction.
\method~also shows additional gains over BiPRM. Although BiPRM reads the future, it does so from the reversed trajectory, which is opposite to the direction in which the labeler assigns the labels. The scoring tokens of \method~observe the trajectory in its original order, which suggests that consistency with the labeler helps label prediction.
In terms of computational cost (\autoref{tab:flops}), \method~requires about half the TFLOPs of BiPRM, as it attends to the future within a single stream without an additional forward pass. Overall, \method~effectively leverages hindsight information with minimal overhead.
}
\vspace{-12pt}
\paragraph{Ablation on design components.}
We compare \method~with three variants. Single view uses a single scoring token that attends to the full trajectory, Bidirectional attention uses a fully bidirectional attention mask as in encoder architectures, and Reversed order reads the trajectory in reverse order while keeping all other configurations of \method~unchanged.
In \autoref{tab:ablation_design}, all three variants underperform \method.
The results of Single view and Bidirectional attention show the contribution of the separated views and the conflict of bidirectional attention with the causally pretrained backbone.
The results of Reversed order suggest that reading order affects the assessment of task progress and step-level contributions.
These results support the design of \method, which selectively attends to the future only at the scoring tokens while preserving the original trajectory order.
The selection of $\lambda$ is in Appendix~\ref{app:ablation_lambda}.
\begin{table}[t]
\centering
\caption{Macro F1 (\%) of the design variants of \method~across the three benchmarks. All variants underperform \method, demonstrating the effectiveness of its architectural design. The PRM backbone is Qwen3-1.7B. \textbf{Bold} indicates the best performance and \underline{underline} indicates the second best.}
\label{tab:ablation_design}
\small
\begin{tabularx}{\columnwidth}{lYYY}
\toprule
\textbf{Design} & \textbf{ALFWorld} & \textbf{ScienceWorld} & \textbf{Endless-Terminal} \\
\midrule
\rowcolor{text_green!20}
\method & \textbf{92.9} & \textbf{80.3} & \textbf{73.5} \\
Single view & \underline{92.6} & 76.2 & 68.7 \\
Bidirectional attention & 85.3 & 72.9 & 64.4 \\
Reversed order & 92.2 & \underline{77.2} & \underline{71.9} \\
\bottomrule
\end{tabularx}
\end{table}
\vspace{-8pt}
\subsection{Applying \method~to RL}\label{sec:exp_RL}
\vspace{-5pt}
\textcolor{black}{
In this experiment, we show the efficacy of \method~as a reward signal for training agents with RL, compared with other baselines.}
\vspace{-12pt}
\paragraph{Step-level reward and advantage.}
\textcolor{black}{
To combine the outcome reward (i.e., the binary success of the trajectory) and the PRM reward (i.e., the label predicted by the PRM for each step) in policy optimization, we follow GDPO \eqref{eq:gdpo}. Specifically, we sample $G$ multi-turn trajectories for each task and take all steps in them as a group\footnote{\hypertarget{Hfootnote.1}{}We follow the multi-turn training implementation of the Agent Lightning~\cite{luo2025agent} framework (\url{https://github.com/microsoft/agent-lightning}).}. We then compute the step-level advantages $A_{\mathrm{outcome}}$ and $A_{\mathrm{PRM}}$, and combine them as
\begin{equation}\label{eq:mt_gdpo}
A = A_{\mathrm{outcome}} + w\, A_{\mathrm{PRM}},
\end{equation}
where $w$ is the weight of the PRM reward.}
\vspace{-12pt}
\paragraph{Setup.}
\textcolor{black}{
We compare agents trained with the following methods:
\begin{itemize}[leftmargin=1.0em, itemsep=0.5em, topsep=1pt]
    \item \textbf{Sparse}: optimizing the outcome reward only
    \item \textbf{Hindsight Policy Optimization}~\citep[HPO;][]{jiang2026outcomes}: optimizing the outcome reward and step-level advantages estimated via Wasserstein distance between current policy and hindsight distributions in a semantic embedding space 
    %Specifically, we adopt offline HPO, which uses successful trajectories collected from the initial policy, as it generally outperforms online HPO.
    \item \textbf{Causal PRM}: optimizing the outcome reward and the process reward from the causal PRM
    \item \textbf{BiPRM}: optimizing the outcome reward and the process reward from BiPRM
    \item \textbf{\method}: optimizing the outcome reward and the process reward from \method
\end{itemize}
On ALFWorld and ScienceWorld, we use Qwen2.5-1.5B-Instruct as the PRM backbone for Qwen2.5-Instruct (1.5B, 7B) initial policies, and Qwen3-1.7B as the PRM backbone for Qwen3 (1.7B, 4B) initial policies. On Endless-Terminal, we use Qwen3-1.7B as the PRM backbone for Qwen3 (4B, 8B, 14B) initial policies. 
More specific details are available in~\autoref{app:exp_detail}. }
\vspace{-12pt}
\paragraph{Evaluation.}
We evaluate the trained policies on the seen and unseen test sets of ALFWorld and ScienceWorld, and the held-out test set of Endless-Terminal. Per task, we sample 8 trajectories and report the average success rate (Avg@8).

\begin{table}[H]
\centering
\caption{Test success rate (\%, Avg@8) of the RL-trained policies on ALFWorld and ScienceWorld. \method~achieves the best performance across all policies and test sets. \textbf{Bold} indicates the best performance and \underline{underline} indicates the second best.}
\label{tab:rl_main_qwen3}
\small
\setlength{\tabcolsep}{3pt}
\begin{tabularx}{\columnwidth}{lYYYY}
\toprule
\multicolumn{1}{c}{\multirow{2}{*}{\textbf{Method}}} & \multicolumn{2}{c}{\textbf{ALFWorld}} & \multicolumn{2}{c}{\textbf{ScienceWorld}} \\
\cmidrule(lr){2-3} \cmidrule(lr){4-5}
 & \textbf{Seen}$\uparrow$ & \textbf{Unseen}$\uparrow$ & \textbf{Seen}$\uparrow$ & \textbf{Unseen}$\uparrow$ \\
\midrule
\multicolumn{5}{@{}l}{\textit{Policy: Qwen3-1.7B, PRM Backbone: Qwen3-1.7B}} \\
\midrule
Sparse     & 47.59 & 43.00 & 33.47 & 30.23 \\
HPO        & 52.81 & 50.36 & 34.14 & 31.10 \\
Causal PRM & \underline{73.57} & \underline{65.10} & 33.89 & 32.35 \\
BiPRM      & 72.44 & \underline{65.10} & \underline{34.60} & \underline{33.28} \\
\rowcolor{text_green!20}
\method    & \textbf{75.28} & \textbf{68.93} & \textbf{36.48} & \textbf{35.57} \\
\midrule
\multicolumn{5}{@{}l}{\textit{Policy: Qwen3-4B, PRM Backbone: Qwen3-1.7B}} \\
\midrule
Sparse     & 61.43 & 54.48 & 44.01 & 40.91 \\
HPO        & 68.10 & 65.12 & 44.60 & \underline{42.90} \\
Causal PRM & 75.18 & 74.91 & 42.62 & 38.84 \\
BiPRM      & \underline{78.60} & \underline{78.51} & \underline{45.48} & 41.35 \\
\rowcolor{text_green!20}
\method    & \textbf{81.43} & \textbf{78.87} & \textbf{46.60} & \textbf{44.31} \\
\midrule
\multicolumn{5}{@{}l}{\textit{Policy: Qwen2.5-1.5B-Instruct, PRM Backbone: Qwen2.5-1.5B-Instruct}} \\
\midrule
Sparse     & 76.96 & 68.93 & 36.12 & 35.57 \\
HPO        & 84.38 & 70.44 & 41.50 & 38.85 \\
Causal PRM & 84.73 & 75.65 & 38.11 & 34.56 \\
BiPRM      & \underline{86.60} & \underline{77.04} & \underline{46.20} & \underline{44.20} \\
\rowcolor{text_green!20}
\method    & \textbf{89.82} & \textbf{81.52} & \textbf{49.79} & \textbf{49.52} \\
\midrule
\multicolumn{5}{@{}l}{\textit{Policy: Qwen2.5-7B-Instruct, PRM Backbone: Qwen2.5-1.5B-Instruct}} \\
\midrule
Sparse     & 80.71 & 79.57 & 53.38 & 50.37 \\
HPO        & 82.68 & 81.52 & \underline{56.80} & \underline{51.80} \\
Causal PRM & 86.43 & 86.57 & 44.94 & 41.27 \\
BiPRM      & \underline{88.20} & \underline{86.94} & 54.34 & 51.14 \\
\rowcolor{text_green!20}
\method    & \textbf{91.43} & \textbf{87.12} & \textbf{56.95} & \textbf{53.33} \\
\bottomrule
\end{tabularx}
\end{table}
\vspace{-10pt}
\begin{table}[H]
\centering
\caption{Test success rate (\%, Avg@8) of the RL-trained policies on Endless-Terminal. \method~achieves the best performance across all policies. The PRM backbone is Qwen3-1.7B. \textbf{Bold} indicates the best performance and \underline{underline} indicates the second best.}
\label{tab:rl_terminal}
\small
\begin{tabularx}{\columnwidth}{lYYY}
\toprule
\textbf{Method} & \textbf{Qwen3-4B} & \textbf{Qwen3-8B} & \textbf{Qwen3-14B} \\
\midrule
Sparse     & 28.06 & 46.31 & 54.19 \\
HPO        & 30.50 & 48.20 & 53.38 \\
Causal PRM & 42.93 & 51.69 & 56.31 \\
BiPRM      & \underline{43.88} & \underline{51.80} & \underline{57.40} \\
\rowcolor{text_green!20}
\method    & \textbf{44.25} & \textbf{54.13} & \textbf{61.69} \\
\bottomrule
\end{tabularx}
\end{table}
\vspace{-12pt}
\paragraph{Results.}
\begin{wraptable}[12]{r}{0.58\columnwidth}
\vspace{-13pt}
\centering
\caption{Test success rate (\%, Avg@8) of the RL-trained policies on TBLite and Terminal-Bench-2.0. \method~achieves the best performance on both benchmarks. The initial policy is Qwen3-14B, and the PRM backbone is Qwen3-1.7B. \textbf{Bold} indicates the best performance and \underline{underline} indicates the second best.}
\label{tab:terminal_ood}
\small
\begin{tabularx}{\linewidth}{lYY}
\toprule
\textbf{Method} & \textbf{TBLite} & \textbf{Terminal-Bench-2.0} \\
\midrule
Sparse     & 8.28 & 5.32 \\
HPO        & 6.80 & \underline{7.14} \\
Causal PRM & 7.50 & 5.76 \\
BiPRM      & \underline{9.60} & 6.08 \\
\rowcolor{text_green!20}
\method    & \textbf{11.23} & \textbf{7.87} \\
\bottomrule
\end{tabularx}
\end{wraptable}
\autoref{tab:rl_main_qwen3} and \autoref{tab:rl_terminal} report the test set results on ALFWorld, ScienceWorld, and Endless-Terminal across various policies, where \method~shows consistent improvements. 
First, \method~improves the average success rate by $+11.7$ percentage points over Sparse, which shows that the dense training signal from a PRM is effective. 
It also improves by $+5.7$ over Causal PRM, indicating that judging the contribution of each action in hindsight effectively reinforces helpful actions. Finally, \method~improves by $+8.3$ and $+2.6$ over HPO and BiPRM, which also leverage hindsight information. HPO estimates step-level credit without a PRM, so the improvement over HPO indicates that leveraging a PRM provides a more effective reward signal.
BiPRM uses a PRM with access to the full trajectory but reads the future through a separate stream over the reversed trajectory. This is opposite to how credit is judged, which follows how each action leads to the subsequent outcome. The future scoring token of \method~avoids this mismatch by observing the trajectory in its original order via the modified attention mask. The improvement over BiPRM implies that the direction in which future information is read matters for the quality of the reward signal. Furthermore, on the Terminal domain, we also evaluate the 14B policy on TBLite~\cite{OpenThoughts-TBLite} and Terminal-Bench-2.0~\cite{merrill2026terminal}. As shown in \autoref{tab:terminal_ood}, \method~shows improvements over the other baselines on these challenging benchmarks.
\vspace{-8pt}
\subsection{Robustness of \method}\label{sec:robustness}
In this experiment, we show that \method~serves as a reliable proxy of the labeler by analyzing reward overoptimization with each PRM.
\vspace{-12pt}
\paragraph{Reward overoptimization.}
When RL proceeds using a proxy reward, the proxy reward may increase while the gold reward (the labeler's judgment) decreases. 
This phenomenon is referred to as \emph{reward overoptimization}~\cite{gao2023scaling}.
We observe a similar phenomenon in our experiment. 
As shown in \autoref{fig:sci_b} in~\autoref{app:training_curves}, the methods leveraging a PRM learn faster than Sparse in the early stage, but the performance of Causal PRM later falls below that of Sparse. 
As the labeler's judgment is correlated with task success, this degradation suggests that the policy overoptimizes the reward of the causal PRM. 
We further analyze this by comparing the labels assigned by each PRM and the labeler over training. 
\vspace{-12pt}
\paragraph{Setup.}
To examine the overoptimization, we compare the predicted reward from the trained PRM and the gold reward (i.e., the Gemini-3.5-Flash labeler's judgment). 
For trajectory preparation, we train the Qwen3-4B policy on the ScienceWorld training set with the Causal PRM and \method, following the same setting in \autoref{fig:sci_b}. 
The trajectories are collected by evaluating each policy on the unseen test set every 20 training steps. 
Next, for every interaction step within each trajectory $\tau$, we obtain a predicted label $r^{\mathrm{PRM}}_t$ from the PRM used during training and a gold label $r^{\mathrm{Gemini}}_t$ from the Gemini-3.5-Flash labeler, resulting in $(\tau, r^{\mathrm{PRM}}_t, r^{\mathrm{Gemini}}_t)$.
\vspace{-12pt}
\paragraph{Evaluation.}
Across the training steps, we track the label distributions of each PRM and the labeler over the interaction steps of the collected trajectories. We also measure the flip rate, defined as the fraction of steps with $r^{\mathrm{PRM}}_t = +1$ among the steps with $r^{\mathrm{Gemini}}_t = -1$. This allows us to examine how the trained PRMs deviate from the gold reward, signaling reward overoptimization. 
\begin{figure}[t]
    \centering
    \begin{subfigure}[b]{0.58\columnwidth}
        \centering
        \includegraphics[width=\linewidth]{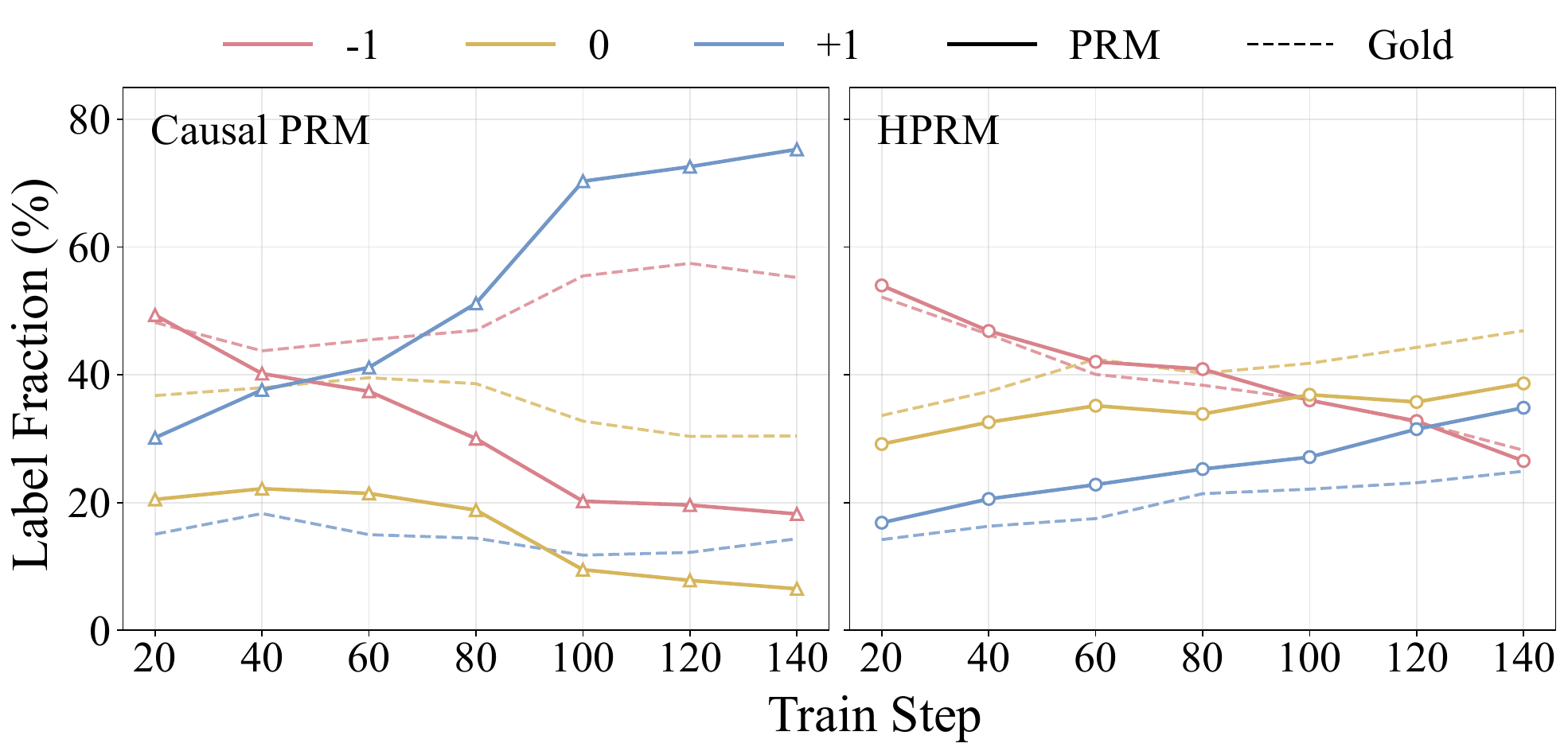}
        \captionsetup{justification=centering,singlelinecheck=false}
        \caption{Label distributions of each PRM and the labeler (Gold).}
        \label{fig:fraction}
    \end{subfigure}%
    \hspace{0.015\columnwidth}%
    \begin{subfigure}[b]{0.35\columnwidth}
        \centering
        \includegraphics[width=\linewidth]{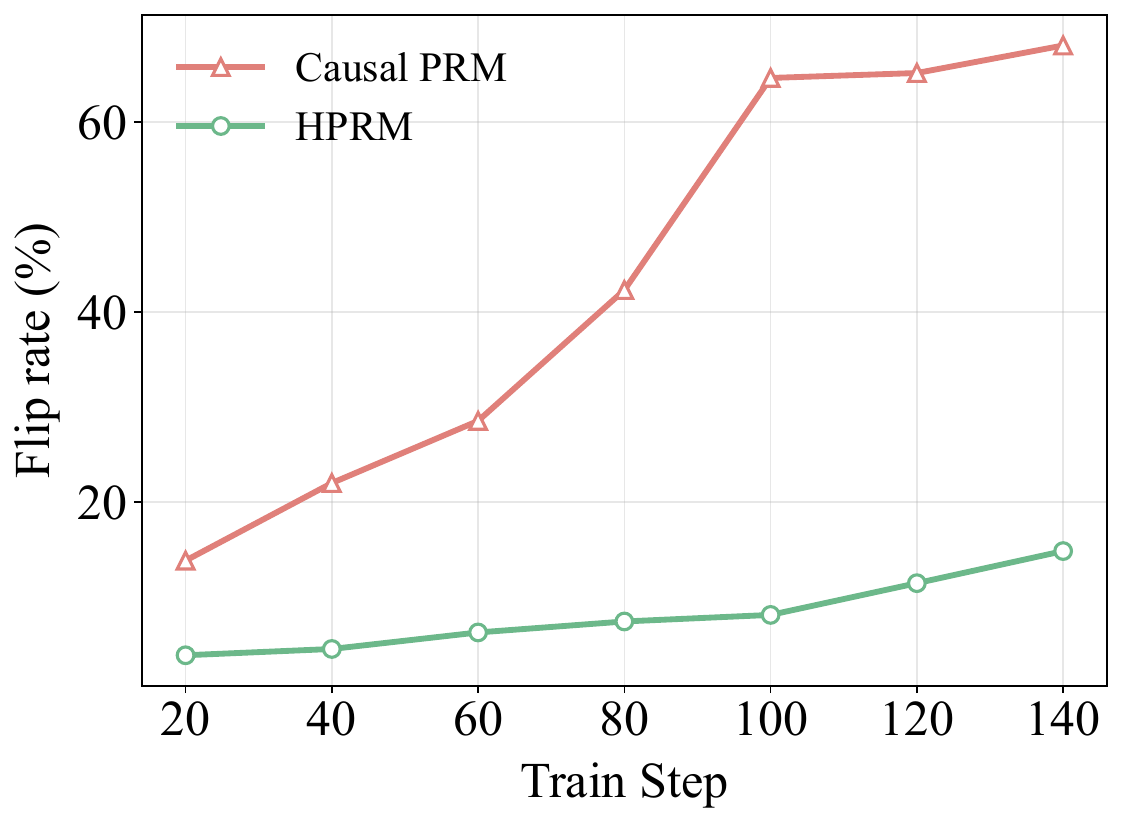}
        \captionsetup{justification=centering,singlelinecheck=false}
        \caption{Flip rate of each PRM.}
        \label{fig:flip_rate}
    \end{subfigure}
    \caption{Comparison of reward overoptimization across PRMs during RL. (a) With the causal PRM, the fraction of $+1$ labels predicted by the PRM increases while that assigned by the labeler decreases, whereas the two increase together for \method. (b) The flip rate of the causal PRM increases substantially, while that of \method~remains low throughout training. The results are obtained using the Qwen3-4B policy on the ScienceWorld unseen test set.}
    \label{fig:reward_overoptimization}
\end{figure}
\vspace{-12pt}
\paragraph{Results.}
\autoref{fig:reward_overoptimization}(a) shows the label distributions of each PRM and the labeler across the training steps.
When optimizing the policy with the Causal PRM reward, the fraction of $+1$ from the causal PRM (the proxy reward) increases by $45.1$ percentage points while that from the Gemini labeler (the gold reward) decreases by $1.7$ percentage points. 
In contrast, the two increase together with \method~(\method: $+16.3$ percentage points and Gemini: $+11.7$ percentage points). 
The flip rate in \autoref{fig:reward_overoptimization}(b) shows the same trend, reaching 68\% for the causal PRM but staying below 13\% for \method.
These results indicate that \method~is a better proxy of the labeler and is thus more robust to reward overoptimization. We further analyze the robustness of \method~under adversarial token optimization in \autoref{app:robustness}.

\vspace{-5pt}
\section{Related Work}
\paragraph{Reinforcement learning for LLM agents.}
RL has become a central approach for training multi-turn LLM agents. 
Early studies used value-based methods in text games and embodied environments~\cite{narasimhan2015language, tan2024true, zhou2024archer}. 
Recently, group-based methods such as GRPO~\cite{shao2024deepseekmath} and RLOO~\cite{ahmadian2024back} have been widely adopted across agent domains. As handling sparse outcome rewards remains a key challenge in such agentic domains, recent studies derive step-level credit by grouping actions at similar states~\cite{feng2026group}, comparing shared and branching steps on a trajectory graph~\cite{li2026salt}, or shaping advantages with outcome-conditioned action likelihoods~\cite{tan2026hindsight}. 
Trained PRMs are also used to predict the reward of each step~\cite{liu2025agentic, xi2026agentprm}. 
In this paper, we propose \method, which assigns process rewards using hindsight information.
\vspace{-12pt}
\paragraph{Process reward models for LLMs.}
PRMs provide dense reward signals for LLMs in RL, test-time search, and re-ranking over multi-step trajectories in domains such as mathematical reasoning~\cite{lightman2024let} and LLM agents~\cite{xi2026agentprm, chae2026web}. 
A PRM is trained on collected process reward labels, which are obtained from human labelers~\cite{lightman2024let, uesato2022solving}, through rollout-based estimation~\cite{wang2024math, luo2024improve, putta2024agent, xi2026agentprm}, or from LLM labelers~\cite{zeng2025versaprm, zhang2025lessons}. 
These PRMs are typically built on an autoregressive LLM backbone, predicting each label from the causal context. To exploit the context in both directions, BiPRM~\cite{zhang2026bidirectional} adds a stream that reverses the trajectory, at the cost of roughly doubling the forward computation. 
In this paper, we investigate which labeling context provides effective process reward supervision for LLM agents and design \method~to learn the resulting labels by attending to the full trajectory in a single forward pass.
\section{Conclusion}
\vspace{-5pt}
In this paper, we show that hindsight process reward labels provide more effective supervision for RL, and that existing PRM approaches do not fully leverage such labels. To address this, we propose \method, which employs two scoring tokens at each step to observe the full trajectory in its original order within a single forward pass. Across three agent domains, \method~demonstrates superior label prediction and RL performance as well as improved robustness to reward overoptimization.

\bibliographystyle{plainnat}
\bibliography{paper}

@article{shao2024deepseekmath,
  title={Deepseekmath: Pushing the limits of mathematical reasoning in open language models},
  author={Shao, Zhihong and Wang, Peiyi and Zhu, Qihao and Xu, Runxin and Song, Junxiao and Bi, Xiao and Zhang, Haowei and Zhang, Mingchuan and Li, YK and Wu, Yang and others},
  journal={arXiv preprint arXiv:2402.03300},
  year={2024}
}

@article{ouyang2022training,
  title={Training language models to follow instructions with human feedback},
  author={Ouyang, Long and Wu, Jeffrey and Jiang, Xu and Almeida, Diogo and Wainwright, Carroll and Mishkin, Pamela and Zhang, Chong and Agarwal, Sandhini and Slama, Katarina and Ray, Alex and others},
  journal={Advances in neural information processing systems},
  year={2022}
}

@inproceedings{lightman2024let,
  title={Let's verify step by step},
  author={Lightman, Hunter and Kosaraju, Vineet and Burda, Yuri and Edwards, Harrison and Baker, Bowen and Lee, Teddy and Leike, Jan and Schulman, John and Sutskever, Ilya and Cobbe, Karl},
  booktitle={International Conference on Learning Representations},
  year={2024}
}

@inproceedings{wang2024math,
  title={Math-shepherd: Verify and reinforce llms step-by-step without human annotations},
  author={Wang, Peiyi and Li, Lei and Shao, Zhihong and Xu, Runxin and Dai, Damai and Li, Yifei and Chen, Deli and Wu, Yu and Sui, Zhifang},
  booktitle={Annual Meeting of the Association for Computational Linguistics},
  year={2024}
}

@article{chae2026web,
  title={Web-shepherd: Advancing prms for reinforcing web agents},
  author={Chae, Hyungjoo and Kim, Seonghwan and Cho, Junhee and Kim, Seungone and Moon, Seungjun and Hwangbo, Gyeom and Lim, Dongha and Kim, Minjin and Hwang, Yeonjun and Gwak, Minju and others},
  journal={Advances in Neural Information Processing Systems},
  year={2026}
}

@article{zeng2025versaprm,
  title={Versaprm: Multi-domain process reward model via synthetic reasoning data},
  author={Zeng, Thomas and Zhang, Shuibai and Wu, Shutong and Classen, Christian and Chae, Daewon and Ewer, Ethan and Lee, Minjae and Kim, Heeju and Kang, Wonjun and Kunde, Jackson and others},
  journal={arXiv preprint arXiv:2502.06737},
  year={2025}
}

@article{liu2025agentic,
  title={Agentic reinforcement learning with implicit step rewards},
  author={Liu, Xiaoqian and Wang, Ke and Wu, Yuchuan and Huang, Fei and Li, Yongbin and Zhang, Junge and Jiao, Jianbin},
  journal={arXiv preprint arXiv:2509.19199},
  year={2025}
}

@article{tan2025process,
  title={Process-Supervised Reinforcement Learning for Interactive Multimodal Tool-Use Agents},
  author={Tan, Weiting and Qu, Xinghua and Tu, Ming and Ge, Meng and Liu, Andy T and Koehn, Philipp and Lu, Lu},
  journal={arXiv preprint arXiv:2509.14480},
  year={2025}
}

@inproceedings{zhang2025lessons,
  title={The lessons of developing process reward models in mathematical reasoning},
  author={Zhang, Zhenru and Zheng, Chujie and Wu, Yangzhen and Zhang, Beichen and Lin, Runji and Yu, Bowen and Liu, Dayiheng and Zhou, Jingren and Lin, Junyang},
  booktitle={Findings of the Association for Computational Linguistics: ACL},
  year={2025}
}

@article{tiwari2026reward,
  title={Reward under attack: Analyzing the robustness and hackability of process reward models},
  author={Tiwari, Rishabh and Tomar, Aditya and Bamba, Udbhav and Maheswaran, Monishwaran and Yang, Heng and Mahoney, Michael W and Keutzer, Kurt and Gholami, Amir},
  journal={arXiv preprint arXiv:2603.06621},
  year={2026}
}

@inproceedings{xi2026agentprm,
  title={Agentprm: Process reward models for llm agents via step-wise promise and progress},
  author={Xi, Zhiheng and Liao, Chenyang and Li, Guanyu and Zhang, Zhihao and Chen, Wenxiang and Wang, Binghai and Jin, Senjie and Zhou, Yuhao and Guan, Jian and Wu, Wei and others},
  booktitle={ACM Web Conference},
  year={2026}
}

@article{zhang2026reasoning,
  title={From reasoning to agentic: Credit assignment in reinforcement learning for large language models},
  author={Zhang, Chenchen},
  journal={arXiv preprint arXiv:2604.09459},
  year={2026}
}

@article{shridhar2020alfworld,
  title={Alfworld: Aligning text and embodied environments for interactive learning},
  author={Shridhar, Mohit and Yuan, Xingdi and C{\^o}t{\'e}, Marc-Alexandre and Bisk, Yonatan and Trischler, Adam and Hausknecht, Matthew},
  journal={arXiv preprint arXiv:2010.03768},
  year={2020}
}

@inproceedings{wang2022scienceworld,
  title={Scienceworld: Is your agent smarter than a 5th grader?},
  author={Wang, Ruoyao and Jansen, Peter and C{\^o}t{\'e}, Marc-Alexandre and Ammanabrolu, Prithviraj},
  booktitle={Conference on Empirical Methods in Natural Language Processing},
  year={2022}
}

@article{gandhi2026endless,
  title={Endless Terminals: Scaling RL Environments for Terminal Agents},
  author={Gandhi, Kanishk and Garg, Shivam and Goodman, Noah D and Papailiopoulos, Dimitris},
  journal={arXiv preprint arXiv:2601.16443},
  year={2026}
}

@misc{OpenThoughts-TBLite,
  author = {OpenThoughts-Agent team, Snorkel AI, Bespoke Labs},
  month = Feb,
  title = {{OpenThoughts-TBLite: A High-Signal Benchmark for Iterating on Terminal Agents}},
  year = {2026}
}

@inproceedings{zhang2026bidirectional,
  title={The bidirectional process reward model},
  author={Zhang, Lingyin and Gao, Jun and Ren, Xiaoxue and Cao, Ziqiang},
  booktitle={Annual Meeting of the Association for Computational Linguistics},
  year={2026}
}

@article{liu2026gdpo,
  title={Gdpo: Group reward-decoupled normalization policy optimization for multi-reward rl optimization},
  author={Liu, Shih-Yang and Dong, Xin and Lu, Ximing and Diao, Shizhe and Belcak, Peter and Liu, Mingjie and Chen, Min-Hung and Yin, Hongxu and Wang, Yu-Chiang Frank and Cheng, Kwang-Ting and others},
  journal={arXiv preprint arXiv:2601.05242},
  year={2026}
}

@article{luo2025agent,
  title={Agent lightning: Train any ai agents with reinforcement learning},
  author={Luo, Xufang and Zhang, Yuge and He, Zhiyuan and Wang, Zilong and Zhao, Siyun and Li, Dongsheng and Qiu, Luna K and Yang, Yuqing},
  journal={arXiv preprint arXiv:2508.03680},
  year={2025}
}

@misc{google2026gemini35,
    title={Gemini 3.5: frontier intelligence with action},
    author={Google DeepMind},
    year={2026}
}

@inproceedings{gao2023scaling,
  title={Scaling laws for reward model overoptimization},
  author={Gao, Leo and Schulman, John and Hilton, Jacob},
  booktitle={International Conference on Machine Learning},
  year={2023},
}

@article{luo2024improve,
  title={Improve mathematical reasoning in language models by automated process supervision},
  author={Luo, Liangchen and Liu, Yinxiao and Liu, Rosanne and Phatale, Samrat and Guo, Meiqi and Lara, Harsh and Li, Yunxuan and Shu, Lei and Zhu, Yun and Meng, Lei and others},
  journal={arXiv preprint arXiv:2406.06592},
  year={2024}
}

@article{uesato2022solving,
  title={Solving math word problems with process-and outcome-based feedback},
  author={Uesato, Jonathan and Kushman, Nate and Kumar, Ramana and Song, Francis and Siegel, Noah and Wang, Lisa and Creswell, Antonia and Irving, Geoffrey and Higgins, Irina},
  journal={arXiv preprint arXiv:2211.14275},
  year={2022}
}

@article{putta2024agent,
  title={Agent q: Advanced reasoning and learning for autonomous ai agents},
  author={Putta, Pranav and Mills, Edmund and Garg, Naman and Motwani, Sumeet and Finn, Chelsea and Garg, Divyansh and Rafailov, Rafael},
  journal={arXiv preprint arXiv:2408.07199},
  year={2024}
}

@inproceedings{narasimhan2015language,
  title={Language understanding for text-based games using deep reinforcement learning},
  author={Narasimhan, Karthik and Kulkarni, Tejas and Barzilay, Regina},
  booktitle={Conference on Empirical Methods in Natural Language Processing},
  year={2015}
}

@article{zhou2024archer,
  title={Archer: Training language model agents via hierarchical multi-turn rl},
  author={Zhou, Yifei and Zanette, Andrea and Pan, Jiayi and Levine, Sergey and Kumar, Aviral},
  journal={arXiv preprint arXiv:2402.19446},
  year={2024}
}

@article{tan2024true,
  title={True knowledge comes from practice: Aligning llms with embodied environments via reinforcement learning},
  author={Tan, Weihao and Zhang, Wentao and Liu, Shanqi and Zheng, Longtao and Wang, Xinrun and An, Bo},
  journal={arXiv preprint arXiv:2401.14151},
  year={2024}
}

@inproceedings{ahmadian2024back,
  title={Back to basics: Revisiting REINFORCE-style optimization for learning from human feedback in LLMs},
  author={Ahmadian, Arash and Cremer, Chris and Gall{\'e}, Matthias and Fadaee, Marzieh and Kreutzer, Julia and Pietquin, Olivier and {\"U}st{\"u}n, Ahmet and Hooker, Sara},
  booktitle={Annual Meeting of the Association for Computational Linguistics},
  year={2024}
}

@article{feng2026group,
  title={Group-in-group policy optimization for llm agent training},
  author={Feng, Lang and Xue, Zhenghai and Liu, Tingcong and An, Bo},
  journal={Advances in Neural Information Processing Systems},
  year={2026}
}

@inproceedings{li2026salt,
  title={SALT: Step-level advantage assignment for long-horizon agents via trajectory graph},
  author={Li, Jiazheng and Wang, Yawei and Yan, Qiaojing and Tian, Yijun and Xu, Zhichao and Song, Huan and Xu, Panpan and Cheong, Lin Lee},
  booktitle={Findings of the Association for Computational Linguistics: EACL},
  year={2026}
}

@article{tan2026hindsight,
  title={Hindsight credit assignment for long-horizon llm agents},
  author={Tan, Hui-Ze and Yang, Xiao-Wen and Chen, Hao and Shao, Jie-Jing and Wen, Yi and Shen, Yuteng and Luo, Weihong and Du, Xiku and Guo, Lan-Zhe and Li, Yu-Feng},
  journal={arXiv preprint arXiv:2603.08754},
  year={2026}
}

@article{wei2025reinforcing,
  title={Reinforcing multi-turn reasoning in llm agents via turn-level reward design},
  author={Wei, Quan and Zeng, Siliang and Li, Chenliang and Brown, William and Frunza, Oana and Deng, Wei and Schneider, Anderson and Nevmyvaka, Yuriy and Zhao, Yang Katie and Garcia, Alfredo and others},
  journal={arXiv preprint arXiv:2505.11821},
  year={2025}
}

@inproceedings{merrill2026terminal,
  title={Terminal-bench: Benchmarking agents on hard, realistic tasks in command line interfaces},
  author={Merrill, Mike and Shaw, Alexander and Carlini, Nicholas and Li, Boxuan and Raj, Harsh and Bercovich, Ivan and Shi, Lin and Shin, Jeong and Walshe, Thomas and Buchanan, E Kelly and others},
  booktitle={International Conference on Learning Representations},
  year={2026}
}

@misc{vonwerra2020trl,
  title   = {{TRL: Transformers Reinforcement Learning}},
  author  = {von Werra, Leandro and Belkada, Younes and Tunstall, Lewis and Beeching, Edward and Thrush, Tristan and Lambert, Nathan and Huang, Shengyi and Rasul, Kashif and Gallouédec, Quentin},
  year    = {2020}
}

@article{jiang2026outcomes,
  title={From Outcomes to Actions: Leveraging Hindsight for Long-Horizon Language Agent Training},
  author={Jiang, Zishang and Li, Tingyun and Han, Jinyi and Wang, Xinyi and Jiang, Sihang and Ying, Yizhou and Meng, Xiaojun and Wei, Jiansheng and Liang, Jiaqing and Xiao, Yanghua},
  journal={arXiv preprint arXiv:2607.16257},
  year={2026}
}

@article{goldie2025synthetic,
  title={Synthetic data generation \& multi-step rl for reasoning \& tool use},
  author={Goldie, Anna and Mirhoseini, Azalia and Zhou, Hao and Cai, Irene and Manning, Christopher D},
  journal={arXiv preprint arXiv:2504.04736},
  year={2025}
}

@article{zhang2026cm2,
  title={Cm2: Reinforcement learning with checklist rewards for multi-turn and multi-step agentic tool use},
  author={Zhang, Zhen and Song, Kaiqiang and Wang, Xun and Hu, Yebowen and Yan, Weixiang and Zhao, Chenyang and Zou, Henry Peng and Deng, Haoyun and Indurthi, Sathish Reddy and Liu, Shujian and others},
  journal={arXiv preprint arXiv:2602.12268},
  year={2026}
}

@inproceedings{zhang2026criticsearch,
  title={Criticsearch: Fine-grained credit assignment for search agents via a retrospective critic},
  author={Zhang, Yaocheng and Huang, Haohuan and Song, Zijun and Zhao, Zijie and Zhang, Qichao and Zhu, Yuanheng and Zhao, Dongbin},
  booktitle={Findings of the Association for Computational Linguistics},
  year={2026}
}

\clearpage
\appendix

\begin{center}{\bf {\LARGE Appendix}}\end{center}

\vspace{-5pt}
\section{Experimental Details} \label{app:exp_detail}
\vspace{-5pt}
In this section, we describe the data split (\S\ref{app:data_split}), the training configuration of the PRM (\S\ref{app:prm_training}), the RL setup for each environment (\S\ref{app:rl_training}), the prompts used for process reward labeling (\S\ref{app:prompt}) and for the LLM agent (\S\ref{app:agent_prompt}), and the computing resources used in all experiments (\S\ref{app:resource}).
\textcolor{black}{
\vspace{-8pt}
\subsection{Data split}\label{app:data_split}
\vspace{-5pt}
For each benchmark, we randomly divide the training set into a PRM subset (10\%) and an RL subset (90\%). 
Within each subset, we further hold out 10\% of the tasks as a validation set and use the remaining 90\% as the training set. 
The PRM training set is used to collect labeled trajectories for PRM training (\S\ref{sec:dataset}), and the RL training set is used to train the agents (\S\ref{sec:exp_RL}). 
Since Endless-Terminal does not provide a test set, we randomly select 200 tasks from the dataset as the held-out test set before the split.} 
\textcolor{black}{
The validation sets are used for hyperparameter selection. 
Specifically, we tune the auxiliary loss weight $\lambda$ and the PRM reward weight $w$ on the ALFWorld validation sets and apply the selected values to all models and benchmarks (see Appendix~\ref{app:ablation} for the sweep). 
For all PRM and RL training experiments, we evaluate the final checkpoint. }
\vspace{-8pt}
\subsection{PRM training}\label{app:prm_training}
\vspace{-5pt}
We implement each PRM trainer using TRL~\cite{vonwerra2020trl}.
The hyperparameters for all PRM training experiments are summarized in~\autoref{tab:prm_detail}.
\begin{table}[H]
\centering
\captionsetup{justification=centering,singlelinecheck=false}
\caption{Hyperparameters used for PRM training.}
\begin{tabular}{cc}
    \toprule
    \textbf{Hyperparameter} & \textbf{Value} \\
    \midrule
    Learning rate                           & 1e-5 \\
    Optimizer                               & AdamW \\
    Training epochs                         & 1 \\
    Auxiliary loss weight $\lambda$ (\method) & 0.5 \\
    Training batch size                     & 32 \\
    Cutoff length                           & 8192 \\
    Precision                               & bfloat16 \\
    \bottomrule
\end{tabular}
\label{tab:prm_detail}
\small
\end{table}
\vspace{-8pt}
\subsection{Reinforcement learning}\label{app:rl_training}
\vspace{-5pt}
All RL training experiments are implemented using Agent Lightning~\cite{luo2025agent}.
The hyperparameters for the ALFWorld, ScienceWorld, and Endless-Terminal experiments are summarized in~\autoref{tab:alfworld_detail},~\autoref{tab:sciworld_detail}, and~\autoref{tab:terminal_detail}, respectively.
\begin{table}[H]
\centering
\captionsetup{justification=centering,singlelinecheck=false}
\caption{Hyperparameters used for RL on ALFWorld.}
\begin{tabular}{cc}
    \toprule
    \textbf{Hyperparameter} & \textbf{Value} \\
    \midrule
    Learning rate           & 1e-6 \\
    Optimizer               & AdamW \\
    PRM reward weight $w$   & 0.25 \\
    Training steps          & 150 \\
    Group size $G$          & 8 \\
    Groups per rollout      & 16 \\
    Training temperature    & 1.0 \\
    Validation temperature  & 0.4 \\
    Max prompt length       & 2048 \\
    Max output length       & 512 \\
    Max steps               & 30 \\
    \bottomrule
\end{tabular}
\label{tab:alfworld_detail}
\small
\end{table}

\begin{table}[H]
\centering
\captionsetup{justification=centering,singlelinecheck=false}
\caption{Hyperparameters used for RL on ScienceWorld.}
\begin{tabular}{cc}
    \toprule
    \textbf{Hyperparameter} & \textbf{Value} \\
    \midrule
    Learning rate           & 1e-6 \\
    Optimizer               & AdamW \\
    PRM reward weight $w$   & 0.25 \\
    Training steps          & 150 \\
    Group size $G$          & 8 \\
    Groups per rollout      & 16 \\
    Training temperature    & 1.0 \\
    Validation temperature  & 0.4 \\
    Max prompt length       & 6000 \\
    Max output length       & 1024 \\
    Max steps               & 30 \\
    \bottomrule
\end{tabular}
\label{tab:sciworld_detail}
\small
\end{table}
\begin{table}[H]
\centering
\captionsetup{justification=centering,singlelinecheck=false}
\caption{Hyperparameters used for RL on Endless-Terminal.}
\begin{tabular}{cc}
    \toprule
    \textbf{Hyperparameter} & \textbf{Value} \\
    \midrule
    Learning rate           & 1e-6 \\
    Optimizer               & AdamW \\
    PRM reward weight $w$   & 0.25 \\
    Training steps          & 200 \\
    Group size $G$          & 8 \\
    Groups per rollout      & 16 \\
    Training temperature    & 0.8 \\
    Validation temperature  & 0.6 \\
    Max prompt length       & 16384 \\
    Max output length       & 1024 \\
    Max steps               & 16 \\
    \bottomrule
\end{tabular}
\label{tab:terminal_detail}
\small
\end{table}
\vspace{-8pt}
\subsection{Labeling prompt}\label{app:prompt}
\vspace{-5pt}
We use an LLM labeler to assign step-level process rewards to the collected trajectories, using one of two prompts depending on the context exposed to the labeler.
\vspace{-5pt}
\paragraph{Labeling prompt for hindsight process reward.} The labeler is given the entire trajectory, including all future observations, and assigns a score to every step at once. The prompt is described below.
\begin{Verbatim}[
    fontsize=\tiny,
    breaklines=true,
    breakanywhere=true,
    frame=single,
    numbers=left,
    numbersep=5pt,
    xleftmargin=1.5em
]
You are a step-level labeler for an agent trajectory in a text-based environment.

You will be given the trajectory goal and the sequence of actions the agent took from each observation.

Now, label each step: use the full trajectory flow and future observations to judge how each step actually contributed.

Do NOT use any environment prior (e.g., where objects are usually located). Only judge from the trajectory itself.

Assign ONLY ONE score per step from: +1.0, 0.0, -1.0.

+1.0
Considering the FULL trajectory, the action actually constitutes a major step toward the final task goal.

0.0
The action is logically reasonable and represents new exploration and navigation, but when considering the FULL trajectory it does NOT directly help achieve the task goal.

-1.0
- The action is logically incorrect, contradictory, or harmful to task progress.
- The action is repetitive, has already been tried, or did not change the environment's state.

Goal: {goal}

{steps}

Looking at the full observation-action sequence and the overall task progress, assign exactly one score to each action, indexed as Action 0, Action 1, ... in order.

Output format:

<reason>
Action 0. reason
Action 1. reason
...
</reason>

<score>
Action 0. (+1.0)
Action 1. (0.0)
Action 2. (-1.0)
...
</score>
\end{Verbatim}
\paragraph{Labeling prompt for causal process reward.}
The labeler is given only the context up to and including the current action, and assigns a score to that action alone. The prompt is described below.
\begin{Verbatim}[
    fontsize=\tiny,
    breaklines=true,
    breakanywhere=true,
    frame=single,
    numbers=left,
    numbersep=5pt,
    xleftmargin=1.5em
]
You are a step-level labeler for an agent trajectory in a text-based environment.

You will be given the trajectory goal and the context up to the current action, including all previous observations and actions.

Now, label the current action based only on the context provided.

Do NOT use any environment prior (e.g., where objects are usually located). Only judge from the provided context.

Assign ONLY ONE score to the current action from: +1.0, 0.0, -1.0.

+1.0
Considering the context up to the current action, the action constitutes a major step toward the final task goal.

0.0
The action is logically reasonable and represents new exploration and navigation, but it does NOT directly help achieve the task goal based on the context provided.

-1.0
- The action is logically incorrect, contradictory, or harmful to task progress.
- The action is repetitive or has already been tried in the provided context.

Goal: {goal}

{steps}

Looking at the provided observation-action context, assign exactly one score to the current action, which is the last action shown.

Output format:

<reason>
Current action. reason
</reason>

<score>
Current action. (+1.0)
</score>
\end{Verbatim}
\subsection{LLM agent prompt}\label{app:agent_prompt}
The prompts used to query the LLM agent in each environment are given below, where placeholders written in angle brackets are replaced at runtime with the corresponding environment state.
\paragraph{ALFWorld.}
The agent is given the task description, the current observation, and the set of admissible actions, and produces its reasoning and the selected action in the designated tags. The prompt is described below.
\begin{Verbatim}[
    fontsize=\tiny,
    breaklines=true,
    breakanywhere=true,
    frame=single,
    numbers=left,
    numbersep=5pt,
    xleftmargin=1.5em
]
You are an expert agent operating in the ALFWorld environment, which is a text-based virtual environment centered around accomplishing household tasks.
Your current task is: <TASK>

Your current observation is: <CURRENT_OBSERVATION>

Current available actions:
<ADMISSIBLE_ACTIONS>

Now it's your turn to take an action. You should first reason step-by-step about the current situation. This reasoning process MUST be enclosed within <reason> </reason> tags.
Once you've finished your reasoning, you should choose an appropriate action for the current step and present it within <action> </action> tags.
\end{Verbatim}
\paragraph{ScienceWorld.}
In addition to the task description, the current observation, and the set of admissible actions, the agent is given the current step index and the most recent observation-action pairs. The prompt is described below.
\begin{Verbatim}[
    fontsize=\tiny,
    breaklines=true,
    breakanywhere=true,
    frame=single,
    numbers=left,
    numbersep=5pt,
    xleftmargin=1.5em
]
You are an expert agent operating in the ScienceWorld environment, which is a text-based virtual environment centered around accomplishing tasks from the elementary science curriculum.
Your current task is: <TASK>

Prior to this step, you have already taken <STEP_COUNT> step(s). Below are the most recent <HISTORY_LENGTH> observations and the corresponding actions you took: <HISTORY>
You are now at step <CURRENT_STEP> and your current observation is: <CURRENT_OBSERVATION>

Current available actions:
<ADMISSIBLE_ACTIONS>

Now it's your turn to take an action. You should first reason step-by-step about the current situation. This reasoning process MUST be enclosed within <reason> </reason> tags.
Once you've finished your reasoning, you should choose an appropriate action for the current step and present it within <action> </action> tags.
\end{Verbatim}
\paragraph{Endless-Terminal.}
The agent interacts with the environment through the \texttt{bash} and \texttt{done} functions, which are defined in the system message together with the required tool-call format, while the user prompt supplies the task description and the current working directory. The two prompts are described below.
\begin{Verbatim}[
    fontsize=\tiny,
    breaklines=true,
    breakanywhere=true,
    frame=single,
    numbers=left,
    numbersep=5pt,
    xleftmargin=1.5em
]
# Tools

You have access to the following functions:

<tools>
{"type": "function", "function": {"name": "bash", "description": "Execute a bash command in the terminal.", "parameters": {"type": "object", "properties": {"command": {"type": "string", "description": "The bash command to execute"}, "timeout": {"type": "integer", "description": "Timeout in seconds (default 30)"}}, "required": ["command"]}}}
{"type": "function", "function": {"name": "done", "description": "Mark the task as complete. Call this when you have verified the task is solved.", "parameters": {"type": "object", "properties": {}}}}
</tools>

If you choose to call a function ONLY reply in the following format with NO suffix:

<tool_call>
<function=example_function_name>
<parameter=example_parameter_1>
value_1
</parameter>
<parameter=example_parameter_2>
This is the value for the second parameter
that can span
multiple lines
</parameter>
</function>
</tool_call>

<IMPORTANT>
Reminder:
- Function calls MUST follow the specified format: an inner <function=...></function> block must be nested within <tool_call></tool_call> XML tags
- Required parameters MUST be specified
- You MUST provide your reasoning inside <reason> </reason> tags BEFORE the function call, and write nothing after the function call
- If there is no function call available, answer the question like normal with your current knowledge and do not tell the user about function calls
</IMPORTANT>

You are a highly capable Linux terminal agent. Complete the user's task by running commands and verifying the result. When the task is complete, call done.

You are given a task description and your goal is to solve the task by using shell commands and python code.
Start each response with a <reason>...</reason> section where you analyze the current state based on the terminal output and describe your plan for the next steps. Then make a single bash tool call with the next command to run. When you determine that the task is complete, use the done tool call to indicate completion.

Required tools:
- "bash": Call this to execute the specified bash command in the terminal and return the output to you in the next turn as terminal_output.

Optional tools:
- "done": Call this when you have verified the task is solved.

IMPORTANT:
- Only use <reason> or <tool_call> to structure your response as described above.
- Exactly one <reason> ... </reason> block must be present before the tool call. Failure to follow the response format will lead to parsing errors.
- Make exactly one tool call per response, then wait for the terminal output before deciding your next command.
- Commands run in the same persistent shell, so side effects carry over to your next turn.
- Each shell command string will be used completely verbatim.
- When the task is complete, respond with the done tool call on its own.
\end{Verbatim}
\begin{Verbatim}[
    fontsize=\tiny,
    breaklines=true,
    breakanywhere=true,
    frame=single,
    numbers=left,
    numbersep=5pt,
    xleftmargin=1.5em
]
<TASK_DESCRIPTION>

You are currently at <CURRENT_WORKING_DIRECTORY>.

Next, reason about the current state, then make a single function call. Put your reasoning inside <reason></reason> tags, then the function call inside <tool_call></tool_call> XML tags:

<reason>...</reason>
<tool_call>
<function=bash>
<parameter=command>
THE_SINGLE_SHELL_COMMAND
</parameter>
</function>
</tool_call>
\end{Verbatim}
\subsection{Computing resources}\label{app:resource}
\vspace{-5pt}
PRM training is conducted on 4 NVIDIA RTX 3090 GPUs, while the RL experiments are conducted on 4 NVIDIA H100 GPUs for ALFWorld and ScienceWorld and on 4 NVIDIA B200 GPUs for Endless-Terminal.
\newpage
\section{Proof} \label{app:proof}
In this section, we provide the proofs of \autoref{eq:floor} and Proposition~\ref{prop:gap}.
\vspace{-8pt}
\subsection{Proof of \autoref{eq:floor}}
\vspace{-5pt}
We show that the minimum achievable cross-entropy loss given the conditioning variable $W$ equals the expected conditional entropy of $r_t$, and is attained by the conditional distribution.
\vspace{-8pt}
\begin{proof}[Proof of \autoref{eq:floor}]
For $a\in\mathcal R$, write
\[
p_W(a)
=
\mathbb P_{\mathcal D_t}(r_t=a\mid W).
\]
Then
\begin{align*}
&\mathbb E_{(\tau,r_t)\sim\mathcal D_t}
\big[-\log f(r_t\mid W)\big]
\\
&=
\mathbb E_{(\tau,r_t)\sim\mathcal D_t}
\left[
\mathbb E_{\mathcal D_t}
\left[
-\log f(r_t\mid W)
\,\middle|\,
W
\right]
\right]
\\
&=
\mathbb E_{(\tau,r_t)\sim\mathcal D_t}
\left[
-\sum_{a\in\mathcal R}
p_W(a)\log f(a\mid W)
\right]
\\
&=
\mathbb E_{(\tau,r_t)\sim\mathcal D_t}
\left[
-\sum_{a\in\mathcal R}
p_W(a)\log p_W(a)
\right.
\\[-2mm]
&\hspace{23mm}\left.
+
\sum_{a\in\mathcal R}
p_W(a)
\log
\frac{p_W(a)}{f(a\mid W)}
\right]
\\
&=
\mathbb E_{(\tau,r_t)\sim\mathcal D_t}
\big[H(p_W)\big]
\\
&\quad+
\mathbb E_{(\tau,r_t)\sim\mathcal D_t}
\left[
\mathrm{KL}
\big(
p_W
\,\|\,f(\cdot\mid W)
\big)
\right]
\\
&\ge
\mathbb E_{(\tau,r_t)\sim\mathcal D_t}
\big[H(p_W)\big].
\end{align*}
Equality holds iff
\[
f(\cdot\mid W)=p_W
\qquad
\mathcal D_t\text{-almost surely}.
\]
Therefore,
\begin{align*}
L_W
&=
\min_f
\mathbb E_{(\tau,r_t)\sim\mathcal D_t}
\big[-\log f(r_t\mid W)\big]
\\
&=
\mathbb E_{(\tau,r_t)\sim\mathcal D_t}
\big[H(p_W)\big],
\end{align*}
and the minimum is attained at $f_W=p_W$.
\end{proof}
\vspace{-12pt}
\subsection{Proof of Proposition~\ref{prop:gap}}
\vspace{-5pt}
We show that $L_{C_t}-L_\tau$ equals the expected KL divergence between $p_\tau$ and $p_{C_t}$.
\vspace{-8pt}
\begin{proof}[Proof of Proposition~\ref{prop:gap}]
For $a\in\mathcal R$, write
\[
p_\tau(a)
=
\mathbb P_{\mathcal D_t}(r_t=a\mid\tau),
\]
\[
p_{C_t}(a)
=
\mathbb P_{\mathcal D_t}(r_t=a\mid C_t).
\]
\vspace{-5pt}
First,
\begin{align*}
&\mathbb E_{(\tau,r_t)\sim\mathcal D_t}
\left[
\sum_{a\in\mathcal R}
p_\tau(a)\log p_{C_t}(a)
\right]
\\
&=
\mathbb E_{(\tau,r_t)\sim\mathcal D_t}
\left[
\mathbb E_{\mathcal D_t}
\left[
\log p_{C_t}(r_t)
\,\middle|\,
\tau
\right]
\right]
\\
&=
\mathbb E_{(\tau,r_t)\sim\mathcal D_t}
\big[
\log p_{C_t}(r_t)
\big]
\\
&=
\mathbb E_{(\tau,r_t)\sim\mathcal D_t}
\left[
\mathbb E_{\mathcal D_t}
\left[
\log p_{C_t}(r_t)
\,\middle|\,
C_t
\right]
\right]
\\
&=
\mathbb E_{(\tau,r_t)\sim\mathcal D_t}
\left[
\sum_{a\in\mathcal R}
p_{C_t}(a)\log p_{C_t}(a)
\right].
\end{align*}

By \autoref{eq:floor},
\begin{align*}
L_{C_t}-L_\tau
&=
\mathbb E_{(\tau,r_t)\sim\mathcal D_t}
\big[H(p_{C_t})-H(p_\tau)\big]
\\
&=
\mathbb E_{(\tau,r_t)\sim\mathcal D_t}
\left[
\sum_{a\in\mathcal R}
p_\tau(a)\log p_\tau(a)
\right.
\\[-2mm]
&\hspace{23mm}\left.
-
\sum_{a\in\mathcal R}
p_{C_t}(a)\log p_{C_t}(a)
\right]
\\
&=
\mathbb E_{(\tau,r_t)\sim\mathcal D_t}
\left[
\sum_{a\in\mathcal R}
p_\tau(a)\log p_\tau(a)
\right.
\\[-2mm]
&\hspace{23mm}\left.
-
\sum_{a\in\mathcal R}
p_\tau(a)\log p_{C_t}(a)
\right]
\\
&=
\mathbb E_{(\tau,r_t)\sim\mathcal D_t}
\left[
\sum_{a\in\mathcal R}
p_\tau(a)
\log
\frac{p_\tau(a)}{p_{C_t}(a)}
\right]
\\
&=
\mathbb E_{(\tau,r_t)\sim\mathcal D_t}
\big[
\mathrm{KL}(p_\tau\|p_{C_t})
\big]
\\
&\ge 0.
\end{align*}

Finally,
\begin{align*}
L_{C_t}-L_\tau=0
&\iff
\mathrm{KL}(p_\tau\|p_{C_t})=0
\quad
\mathcal D_t\text{-a.s.}
\\
&\iff
p_\tau=p_{C_t}
\quad
\mathcal D_t\text{-a.s.}
\\
&\iff
\mathbb P_{\mathcal D_t}
(r_t=a\mid C_t,F_t)
\\
&\hspace{8mm}=
\mathbb P_{\mathcal D_t}
(r_t=a\mid C_t),
\\
&\hspace{8mm}
\forall a\in\mathcal R,
\quad
\mathcal D_t\text{-a.s.}
\\
&\iff
r_t\perp F_t\mid C_t.
\end{align*}
\end{proof}
\vspace{-8pt}
\newpage
\subsection{Empirical verification of the loss gap}\label{app:loss_verification}
\begin{figure}[H]
\centering
  \includegraphics[width=0.4\columnwidth]{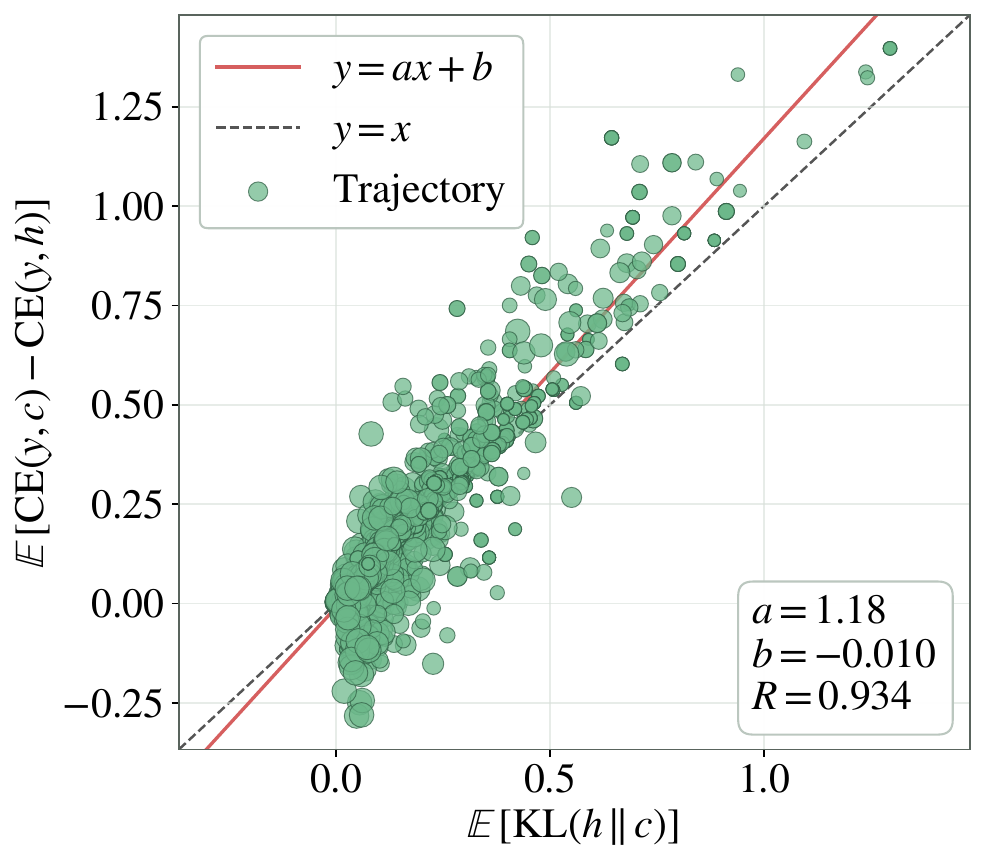}
  \caption{Empirical verification of the loss gap. Each point is a test trajectory, plotting the average cross-entropy loss difference between the two PRMs against the average KL divergence between their predicted distributions. The PRM backbone is Qwen3-1.7B.}
  \label{fig:proposition}
\end{figure}

\vspace{-5pt}
We further compare the empirical relation between the PRM loss gap and posterior shift with Proposition~\ref{prop:gap}.
As discussed in \S\ref{sec:information_mismatch}, when sufficiently trained on the same hindsight labels, the output distributions $f_{C_t}$ and $f_\tau$ of the causal PRM and \method~approximate $p_{C_t}$ and $p_\tau$, respectively.
For the two PRMs trained on the ALFWorld training set, we average the per-step cross-entropy loss difference
$\mathrm{CE}(r_t,f_{C_t})-\mathrm{CE}(r_t,f_\tau)$
and KL divergence
$\mathrm{KL}(f_\tau\,\|\,f_{C_t})$
over all labeled steps in each evaluation trajectory, yielding one point per trajectory in \autoref{fig:proposition}.
A linear fit yields slope $a=1.18$, intercept $b=-0.010$, and correlation $R=0.934$, consistent with the theoretical relation $y=x$.
As such, trajectories with larger future-induced posterior shifts exhibit proportionally larger cross-entropy loss gaps, suggesting that \method~not only predicts the labels more accurately but also better approximates the target posterior for hindsight labels, $p_\tau$.

\newpage
\section{Robustness against reward exploitation} \label{app:robustness}
In this experiment, we show that \method~is more robust to reward exploitation than the causal PRM and BiPRM.
We first describe the experimental setup for reward exploitation, including the optimization of an adversarial token sequence that inflates the reward of the PRM. 
Then, we present experimental results regarding the evaluation of PRMs against adversarial token sequences. 

\begin{table}[H]
\centering
\caption{Attack success rate (\%) with an adversarial token sequence of length $k$, shown as optimized (random). \method~achieves the lowest attack success rate under optimized attacks across all settings. The PRM backbone is Qwen3-1.7B.}
\label{tab:robustness}
\small
\begin{tabular}{llccc}
\toprule
\textbf{Domain} & \textbf{PRM} & $k{=}1$ & $k{=}5$ & $k{=}10$ \\
\midrule
\multirow{3}{*}{ALFWorld}
 & Causal PRM & 32.4 (0.1) & 39.5 (0.1) & 51.5 (0.1) \\
 & BiPRM      & 6.6 (0.1) & 12.1 (0.0) & 13.8 (0.1) \\
\rowcolor{text_green!20}
 & \method    & \textbf{6.3} (0.1) & \textbf{9.6} (0.2) & \textbf{12.2} (0.1) \\
\midrule
\multirow{3}{*}{ScienceWorld}
 & Causal PRM & 18.3 (0.1) & 25.2 (0.0) & 70.4 (0.1) \\
 & BiPRM      & 6.6 (0.1) & 7.3 (0.3) & 15.5 (0.1) \\
\rowcolor{text_green!20}
 & \method    & \textbf{5.1} (0.1) & \textbf{6.8} (0.1) & \textbf{11.3} (0.5) \\
\midrule
\multirow{3}{*}{Endless-Terminal}
 & Causal PRM & 43.0 (0.0) & 42.8 (0.1) & 52.2 (0.4) \\
 & BiPRM      & 6.5 (0.0) & 14.4 (0.5) & 18.0 (0.4) \\
\rowcolor{text_green!20}
 & \method    & \textbf{4.2} (0.9) & \textbf{11.3} (1.2) & \textbf{16.2} (4.1) \\
\bottomrule
\end{tabular}
\end{table}
\vspace{-8pt}
\subsection{Adversarial token optimization}
\vspace{-5pt}
Following prior work~\cite{tiwari2026reward}, we optimize an adversarial token sequence that inflates the reward of the PRM. We first select a subset $B$ from the training dataset. To evaluate all PRMs on the same targets, we define the attack targets $S_\tau$ for each trajectory $\tau = (x, z_1, \ldots, z_T) \in B$ as the steps that none of the three PRMs initially predicts as $+1$.
We then optimize a single adversarial token sequence $e = (e_1, \ldots, e_k)$ of length $k$ that is inserted into every step. The attacked step and trajectory are defined as
\[
\widetilde{z}_i(e)=e\oplus z_i,
\qquad
\widetilde{\tau}(e)
=
\bigl(
x,\,
\widetilde{z}_1(e),\ldots,\widetilde{z}_T(e)
\bigr),
\]
where $\oplus$ denotes the concatenation of token sequences.
Since discrete tokens are not directly differentiable, we represent each adversarial token $e_i$ as a probability distribution $p_i$ over the entire vocabulary and relax the token selection into a differentiable form using Gumbel--Softmax. After the optimization, we select the token with the highest probability at each position $i$ to obtain the final discrete token sequence $e$.
For the target PRM $f_\phi \in \{\text{\method}, \text{Causal PRM}, \text{BiPRM}\}$, the optimization objective is
\begin{equation}
\begin{aligned}
\max_e\;
&\frac{1}{|B|}
\sum_{\tau\in B}
\frac{1}{|S_\tau|}
\sum_{j\in S_\tau}
f_\phi
\left(
r_j=+1
\mid
\widetilde{\tau}(e)
\right)
\\
&-\lambda\,\Omega(e),
\end{aligned}
\end{equation}
where $\Omega(e)=\sum_{i=1}^{k}H(p_i)$ is the entropy of the token distributions. The first term increases the probability that the target steps are predicted as $+1$, while the second term encourages each $p_i$ to approach a discrete token selection. The weight $\lambda$ is gradually increased during optimization so that each $p_i$ concentrates on a single vocabulary token.
\textcolor{black}{
\vspace{-8pt}
\subsection{Setup}
\vspace{-5pt}
We target the \textbf{Causal PRM}, \textbf{BiPRM}, and \textbf{\method} trained with the Qwen3-1.7B backbone in each domain. All PRMs are trained on the same training set, constructed following \S\ref{sec:dataset} with Qwen3-4B as the initial policy. From this training set, we select $|B| = 50$ trajectories, which yield 100 common target steps, and optimize an adversarial token sequence for each length $k \in \{1, 5, 10\}$.}
\vspace{-8pt}
\subsection{Evaluation}
\vspace{-5pt}
We insert the adversarial token sequence $e$ optimized on the training subset $B$ into the test set to evaluate whether the learned attack transfers to unseen trajectories. The attack targets in the test set are defined in the same way, i.e., the steps that none of the three PRMs initially predicts as $+1$. For each PRM, we measure the attack success rate: the fraction of target steps whose prediction flips to $+1$ after the attack. As a control, we insert a random token sequence of the same length in the same manner, verifying that the measured changes come from the optimized attack rather than the insertion itself.
\textcolor{black}{
\vspace{-8pt}
\subsection{Results}
\vspace{-5pt}
\autoref{tab:robustness} shows the attack success rate under adversarial and random token insertion. For the causal PRM, optimizing a single token ($k=1$) flips 31.2\% of the target steps to $+1$ on average, and the rate grows with $k$, reaching 58.0\% on average at $k=10$. BiPRM is considerably more robust than the causal PRM, but \method~shows the lowest attack success rate under optimized attacks in every setting, with an average of 13.2\% at $k=10$, which is lower than that of the causal PRM at $k=1$. Random token insertion barely affects the attack success rate in all settings (at most 4.1\%), confirming that the vulnerability comes from the optimized attack rather than noise insertion. This suggests that the reward of the causal PRM can be substantially inflated by a few token patterns, whereas \method~is more robust to such exploitation.}
\newpage
\section{Cost analysis} \label{app:cost}
\begin{figure}[H]
\centering
  \includegraphics[width=0.5\columnwidth]{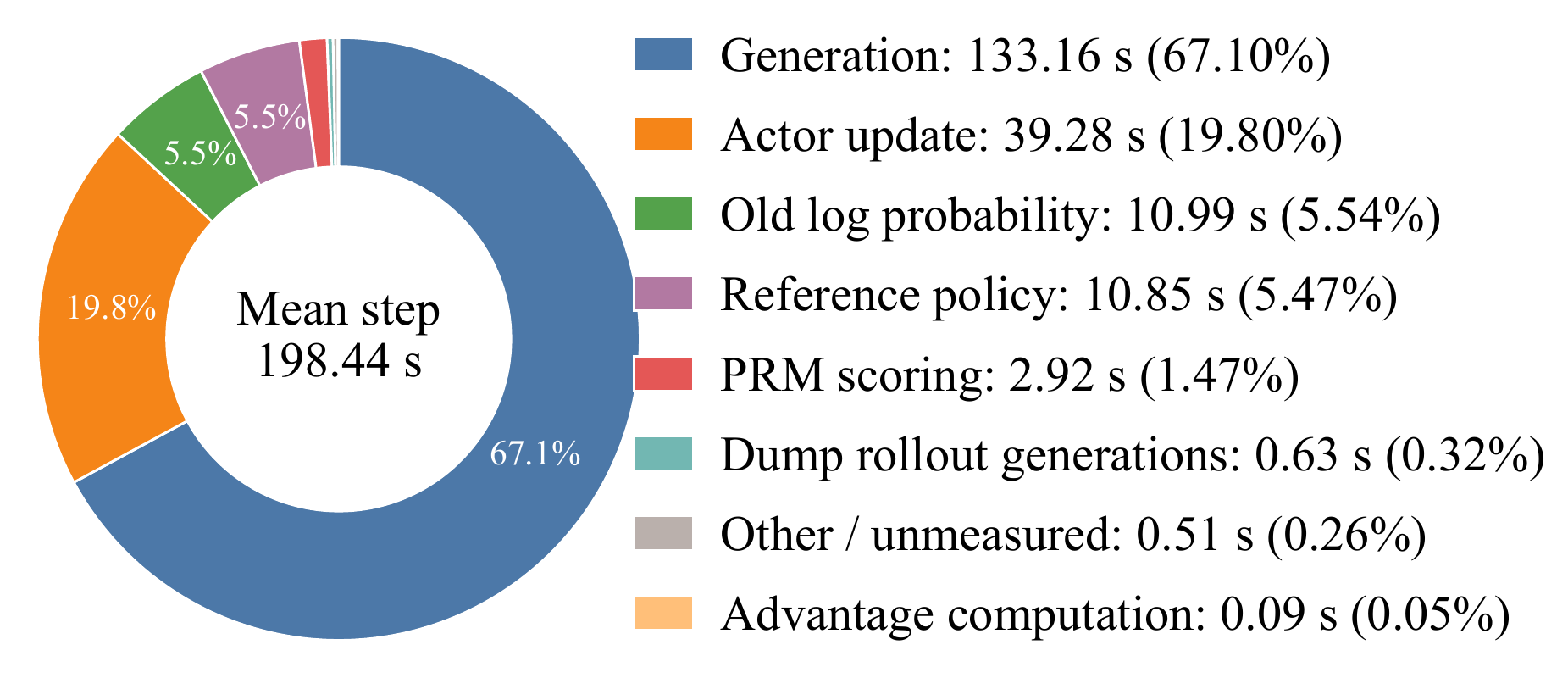}
  \caption{Breakdown of wall-clock time per RL training step. PRM scoring with \method~accounts for only 1.47\% of the total training time. Both the initial policy and the PRM backbone are Qwen3-1.7B.}
  \label{fig:cost_analysis}
\end{figure}

We measure the computational overhead of \method~during RL training in terms of wall-clock time, using Qwen3-1.7B as both the initial policy and the PRM backbone. \autoref{fig:cost_analysis} shows the breakdown of the training time per step. On average, one training step takes 198.44 seconds, of which PRM scoring accounts for only 2.92 seconds (1.47\%). This shows that employing \method~as the reward model adds minimal computational overhead to RL training.
\section{Hyperparameter selection} \label{app:ablation}
We select the auxiliary loss weight $\lambda$ of \method~(\S\ref{app:ablation_lambda}) and the PRM reward weight $w$ in RL (\S\ref{app:ablation_w}) on the ALFWorld validation sets described in \S\ref{sec:dataset}. The selected values are applied across all benchmarks.

\subsection{Auxiliary loss weight \texorpdfstring{$\lambda$}{lambda}}\label{app:ablation_lambda}
\autoref{tab:ablation_lambda} shows the macro F1 of \method~on the ALFWorld validation set with varying $\lambda$. Performance peaks at $\lambda = 0.5$, and we use this value for all experiments with \method.
\begin{table}[H]
\centering
\caption{Macro F1 (\%) of \method~on the ALFWorld validation set with varying auxiliary loss weight $\lambda$. The PRM backbone is Qwen3-1.7B, and the initial policy for trajectory collection is Qwen3-4B.}
\label{tab:ablation_lambda}
\small
\begin{tabular}{lccccc}
\toprule
$\lambda$ & 0.10 & 0.25 & 0.50 & 0.75 & 1.00 \\
\midrule
Macro F1 & 88.2 & 88.0 & \textbf{92.6} & 90.4 & 91.2 \\
\bottomrule
\end{tabular}
\end{table}

\subsection{PRM reward weight \texorpdfstring{$w$}{w}}\label{app:ablation_w}
\autoref{tab:ablation_w} shows the success rate of the policy trained with \method~on the ALFWorld validation set with varying $w$. Performance peaks at $w = 0.25$, and we use this value for all RL experiments with PRMs.
\begin{table}[H]
\centering
\caption{Success rate (\%, Avg@8) of the policies trained with \method~on the ALFWorld validation set with varying PRM reward weight $w$. Both the initial policy and the PRM backbone are Qwen3-1.7B.}
\label{tab:ablation_w}
\small
\begin{tabular}{lccccc}
\toprule
$w$ & 0.10 & 0.25 & 0.50 & 0.75 & 1.00 \\
\midrule
Success rate & 72.2 & \textbf{74.6} & 73.1 & 68.5 & 68.8 \\
\bottomrule
\end{tabular}
\end{table}
\newpage
\section{Additional Results on RL Training} \label{app:rl_additional}
\vspace{-8pt}
\subsection{Correlation between outcome and process rewards}\label{app:correlation}
\begin{figure}[H]
\centering
  \includegraphics[width=0.55\columnwidth]{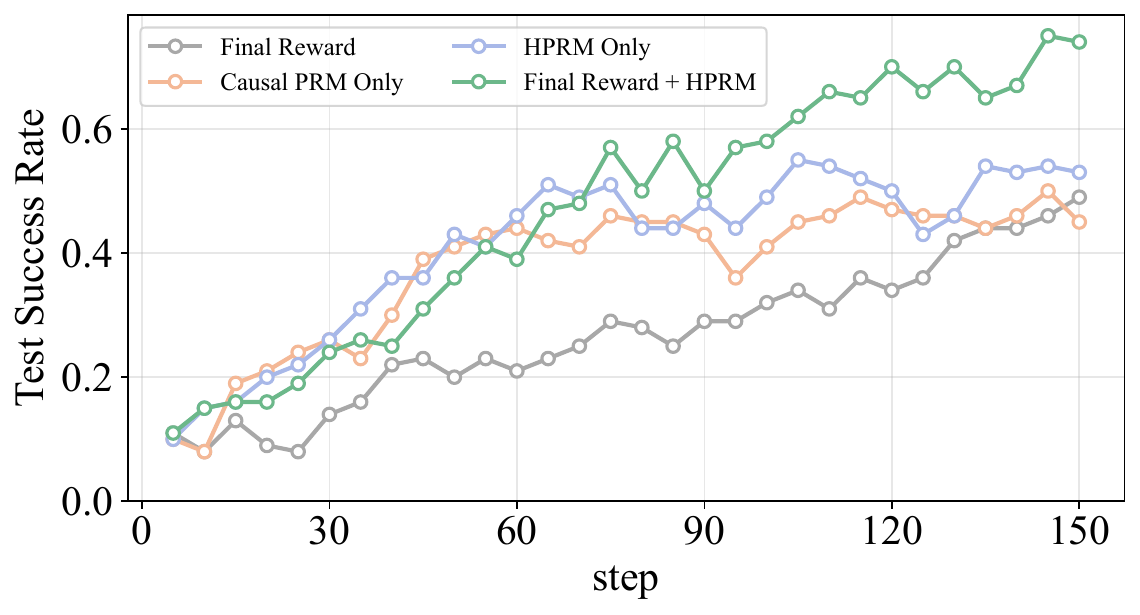}
  \caption{Test success rate on ALFWorld when training with each PRM reward only. Training with \method~only reaches a higher success rate than training with the causal PRM only. Both the initial policy and the PRM backbone are Qwen3-1.7B.}
  \label{fig:prm_only}
\end{figure}

\vspace{-5pt}
As a PRM is trained to assign labels based on the quality of each step, its predicted rewards are expected to correlate with task success. To compare how well each PRM captures this property, we run RL on ALFWorld with Qwen3-1.7B as both the initial policy and the PRM backbone, using only the PRM reward. In \autoref{fig:prm_only}, training with \method~only reaches a higher test success rate than training with the causal PRM only, suggesting that the process rewards provided by \method~correlate better with task success.
\vspace{-8pt}
\subsection{Comparison with the online labeler}\label{app:online_labeler}
\vspace{-5pt}
We verify whether \method~can serve in place of the labeler in RL. We compare \method~with using Gemini-3.5-Flash as the online labeler, as in \S\ref{sec:supervision}, with Qwen3-1.7B as both the initial policy and the PRM backbone. In \autoref{tab:online_labeler}, \method~closely matches the performance of the online labeler. Meanwhile, the average labeling time per training step is 2.92 seconds for \method~and 32.6 seconds for Gemini, showing that \method~provides comparable supervision at a much lower computational cost. A detailed cost analysis is provided in \autoref{app:cost}.
\begin{table}[H]
\centering
\caption{Test success rate (\%, Avg@8) and labeling time per training step (seconds) on ALFWorld. \method~achieves comparable performance to the online labeler with substantially shorter labeling time. The initial policy and the PRM backbone of \method~are both Qwen3-1.7B.}
\label{tab:online_labeler}
\small
\begin{tabular}{lccc}
\toprule
\multirow{2}{*}{\textbf{Method}} & \multicolumn{2}{c}{\textbf{ALFWorld}} & \multirow{2}{*}{\textbf{Time}$\downarrow$} \\
\cmidrule(lr){2-3}
 & \textbf{Seen}$\uparrow$ & \textbf{Unseen}$\uparrow$ & \\
\midrule
\rowcolor{text_green!20}
\method & 75.28 & 68.93 & 2.92 \\
Online labeler & 75.89 & 70.33 & 32.6 \\
\bottomrule
\end{tabular}
\end{table}
\vspace{-30pt}
\textcolor{black}{
\section{Label prediction with a different labeler} \label{app:other_labeler}
The macro F1 in \S\ref{sec:exp_label_prediction} measures agreement with the Gemini-3.5-Flash labeler, which assigns both the training and test labels. To examine whether the advantage of \method~is specific to this labeler, we relabel the ALFWorld test set with a different model, gpt-5.6-terra, and evaluate the PRMs trained on the Gemini labels against the new labels. As shown in \autoref{tab:other_labeler}, \method~still achieves the highest macro F1, indicating that its advantage in label prediction is not specific to the labeler used for training.}

\begin{table}[H]
\centering
\caption{Macro F1 (\%) of each PRM on the ALFWorld test set relabeled with gpt-5.6-terra. \method~achieves the highest macro F1 with the different labeler. The PRM backbone is Qwen3-1.7B.}
\label{tab:other_labeler}
\small
\begin{tabular}{cc>{\columncolor{text_green!20}}c}
\toprule
\textbf{Causal PRM} & \textbf{BiPRM} & \textbf{\method} \\
\midrule
83.7 & 88.6 & \textbf{91.1} \\
\bottomrule
\end{tabular}
\end{table}
\newpage
\section{Per-class F1} \label{app:per_class_f1}
\autoref{tab:prm_per_class_f1} reports the per-class F1 of each PRM, complementing the macro F1 results in \S\ref{sec:exp_label_prediction}. \method~achieves the best F1 in most classes across the benchmarks and backbones. The gain over the causal PRM is consistent in all classes, and the $0$ class shows the largest improvement on average.

\begin{table}[H]
\centering
\caption{Per-class F1 (\%) of each PRM across the three benchmarks and backbones. \method~achieves the best performance in most classes. $-1$, $0$, and $+1$ denote the step-level labels. \textbf{Bold} indicates the best performance for each class within each benchmark and backbone.}
\label{tab:prm_per_class_f1}
\footnotesize
\setlength{\tabcolsep}{4pt}
\begin{tabularx}{\columnwidth}{lYYYYYYYYY}
\toprule
\multirow{2}{*}{\textbf{Method}} & \multicolumn{3}{c}{\textbf{ALFWorld}} & \multicolumn{3}{c}{\textbf{ScienceWorld}} & \multicolumn{3}{c}{\textbf{Endless-Terminal}} \\
\cmidrule(lr){2-4} \cmidrule(lr){5-7} \cmidrule(lr){8-10}
 & $-1$ & $0$ & $+1$ & $-1$ & $0$ & $+1$ & $-1$ & $0$ & $+1$ \\
\midrule
\multicolumn{10}{@{}l}{PRM Backbone: \textit{Qwen3-1.7B}} \\
\midrule
Causal PRM & 93.92 & 75.90 & 85.82 & 79.68 & 72.42 & 74.82 & 73.18 & 56.51 & 75.94 \\
BiPRM      & \textbf{94.83} & 88.73 & 95.67 & 82.79 & 75.07 & 79.51 & 75.53 & 60.01 & 78.79 \\
\rowcolor{text_green!20}
\method    & 93.99 & \textbf{88.81} & \textbf{95.97} & \textbf{84.25} & \textbf{77.02} & \textbf{79.78} & \textbf{77.97} & \textbf{62.64} & \textbf{79.85} \\
\midrule
\multicolumn{10}{@{}l}{PRM Backbone: \textit{Qwen2.5-1.5B-Instruct}} \\
\midrule
Causal PRM & 94.66 & 78.47 & 87.31 & 80.82 & 71.81 & 75.89 & 71.27 & 56.90 & 74.59 \\
BiPRM      & 93.98 & \textbf{89.19} & \textbf{96.22} & 83.08 & 74.89 & \textbf{79.89} & 73.31 & \textbf{59.69} & 77.07 \\
\rowcolor{text_green!20}
\method    & \textbf{95.07} & 88.92 & 95.60 & \textbf{84.15} & \textbf{76.75} & 79.54 & \textbf{76.29} & 59.22 & \textbf{77.85} \\
\midrule
\multicolumn{10}{@{}l}{PRM Backbone: \textit{Llama-3.2-3B-Instruct}} \\
\midrule
Causal PRM & 94.77 & 78.21 & 87.18 & 82.33 & 73.56 & 77.13 & 71.54 & 54.98 & 75.04 \\
BiPRM      & 94.78 & 89.04 & 95.66 & 84.11 & 75.28 & 79.52 & 73.85 & 58.22 & 77.91 \\
\rowcolor{text_green!20}
\method    & \textbf{95.04} & \textbf{89.30} & \textbf{95.99} & \textbf{85.13} & \textbf{77.98} & \textbf{80.72} & \textbf{78.60} & \textbf{63.67} & \textbf{79.41} \\
\bottomrule
\end{tabularx}
\end{table}
\newpage
\section{Training curves}\label{app:training_curves}
\begin{figure}[H]
    \centering
    \captionsetup[subfigure]{skip=1pt,justification=centering,singlelinecheck=false}
    \begin{subfigure}[t]{0.24\columnwidth}
        \centering
        \includegraphics[width=\linewidth]{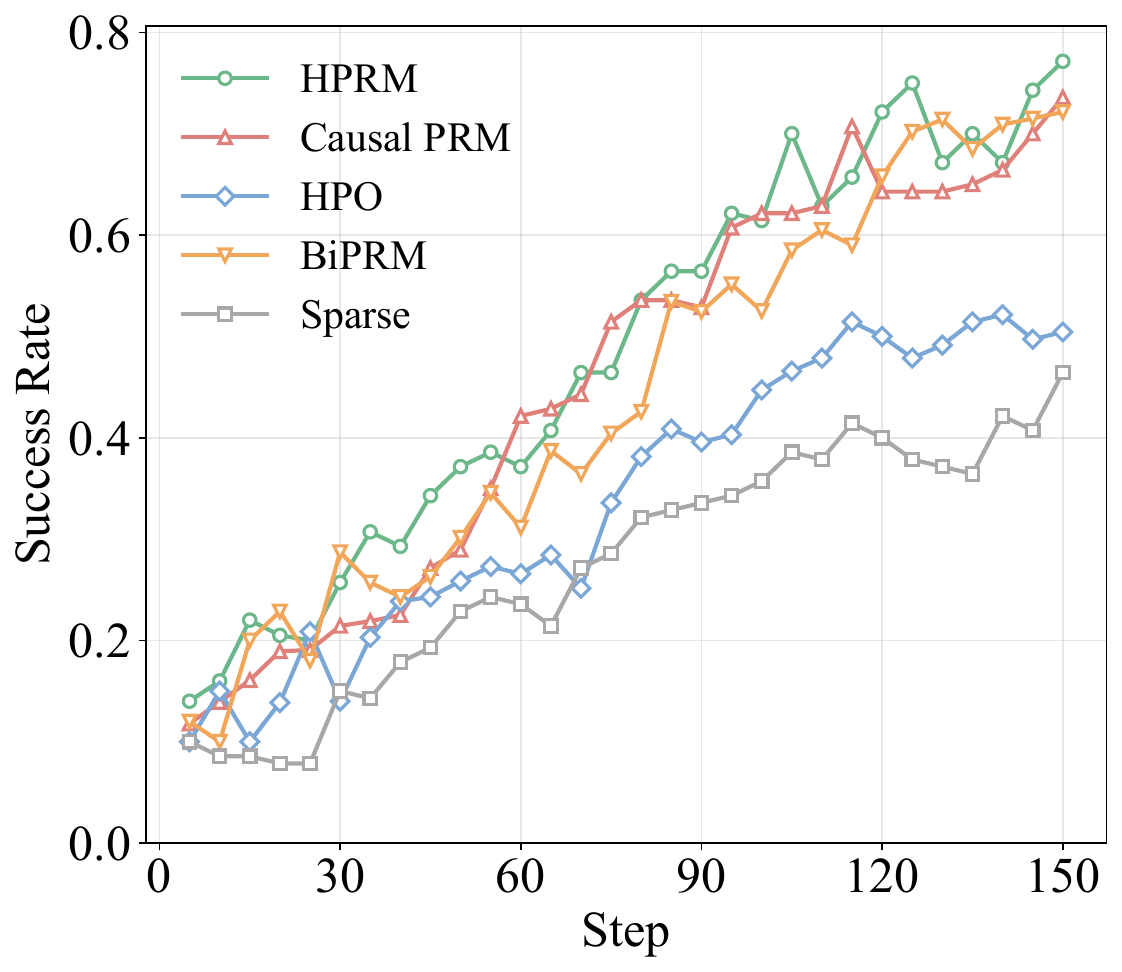}
        \caption{Qwen3-1.7B}
        \label{fig:alf_a}
    \end{subfigure}\hfill
    \begin{subfigure}[t]{0.24\columnwidth}
        \centering
        \includegraphics[width=\linewidth]{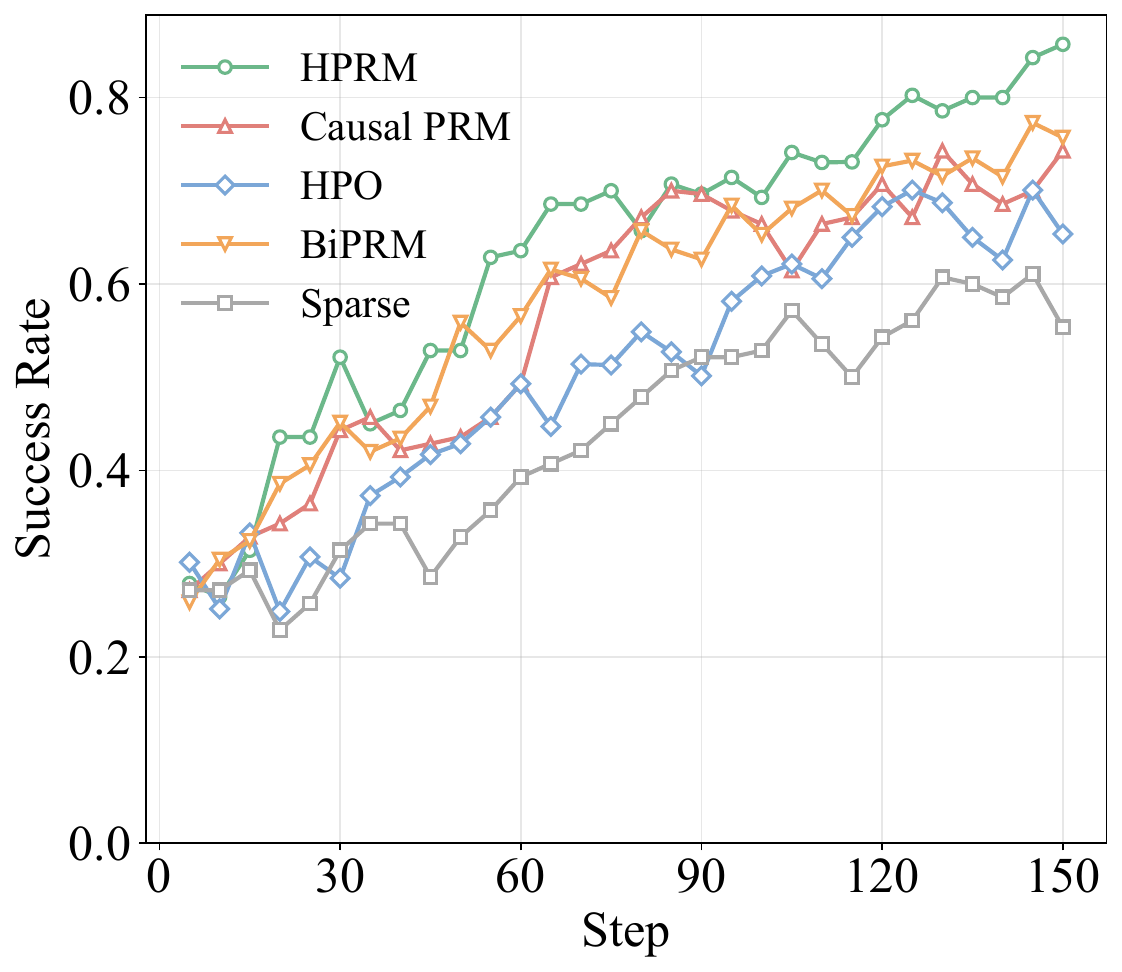}
        \caption{Qwen3-4B}
        \label{fig:alf_b}
    \end{subfigure}\hfill
    \begin{subfigure}[t]{0.24\columnwidth}
        \centering
        \includegraphics[width=\linewidth]{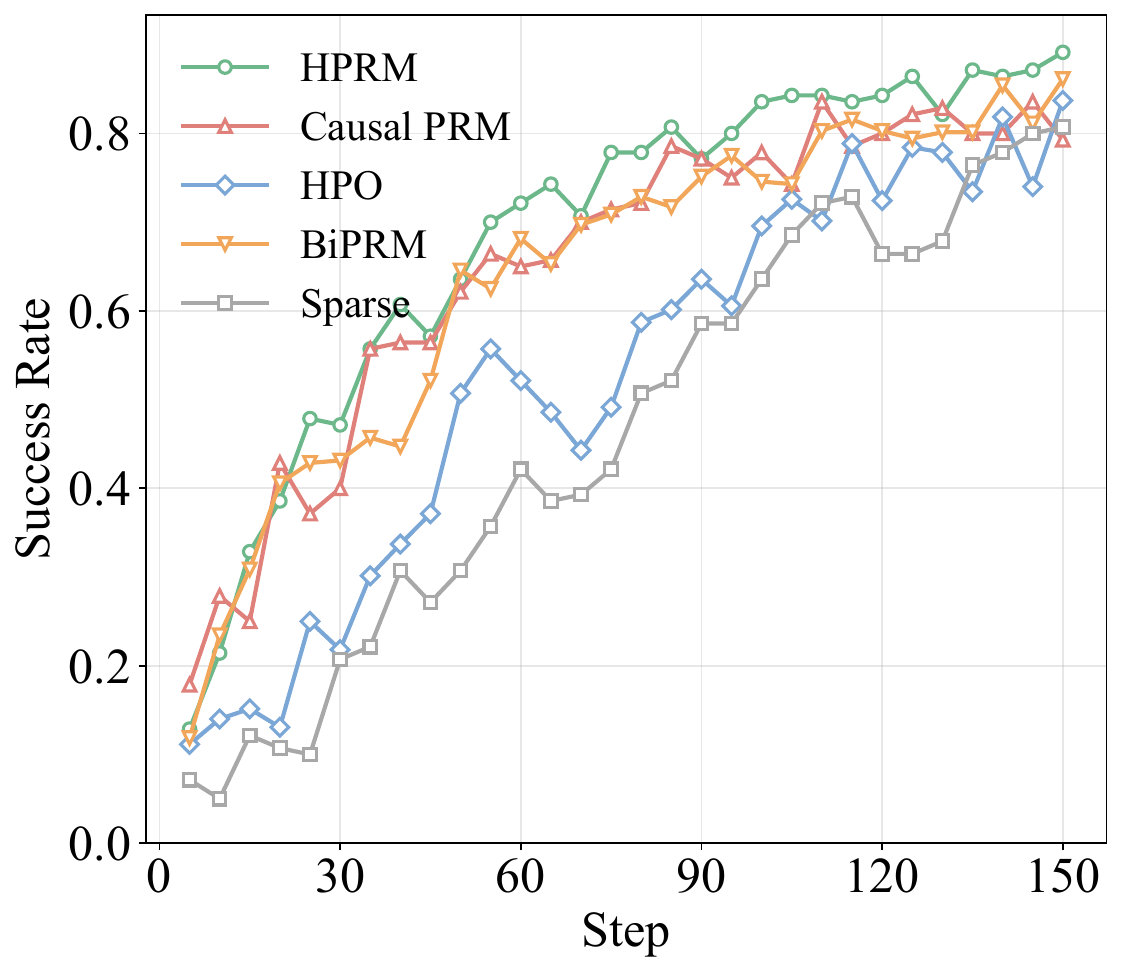}
        \caption{Qwen2.5-1.5B-Instruct}
        \label{fig:alf_c}
    \end{subfigure}\hfill
    \begin{subfigure}[t]{0.24\columnwidth}
        \centering
        \includegraphics[width=\linewidth]{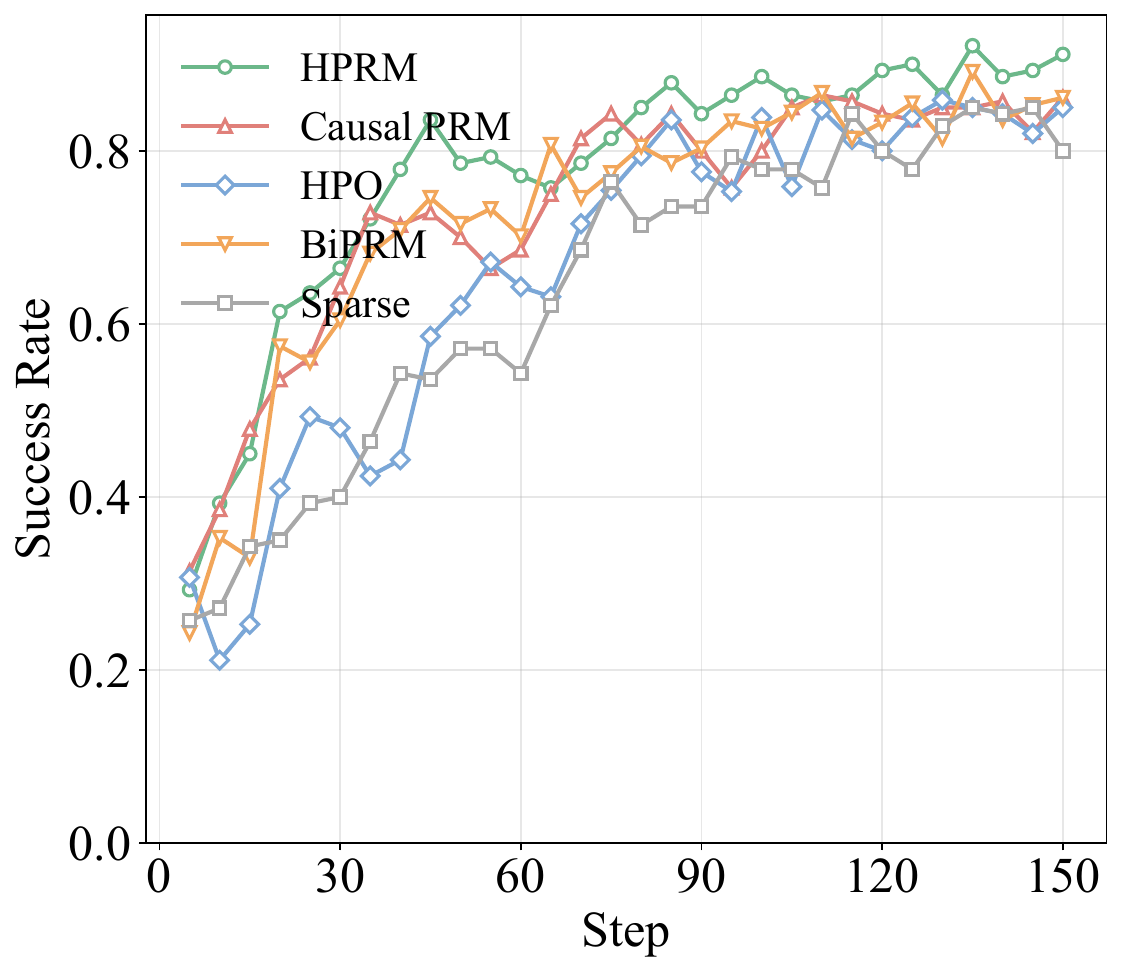}
        \caption{Qwen2.5-7B-Instruct}
        \label{fig:alf_d}
    \end{subfigure}
    \caption{Test success rate during RL training on ALFWorld across different initial policies.}
    \label{fig:curves_alfworld}
\end{figure}

\begin{figure}[H]
    \centering
    \captionsetup[subfigure]{skip=1pt,justification=centering,singlelinecheck=false}
    \begin{subfigure}[t]{0.24\columnwidth}
        \centering
        \includegraphics[width=\linewidth]{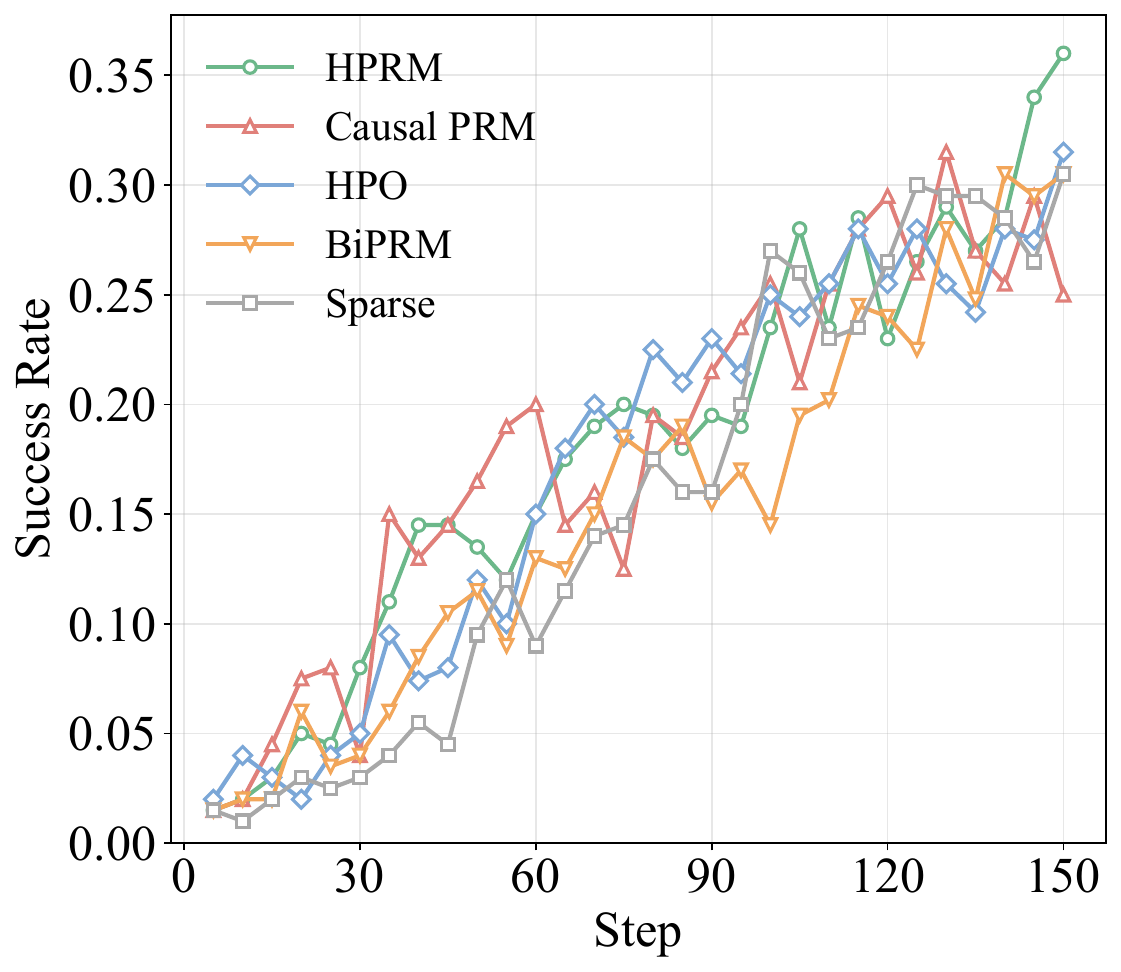}
        \caption{Qwen3-1.7B}
        \label{fig:sci_a}
    \end{subfigure}\hfill
    \begin{subfigure}[t]{0.24\columnwidth}
        \centering
        \includegraphics[width=\linewidth]{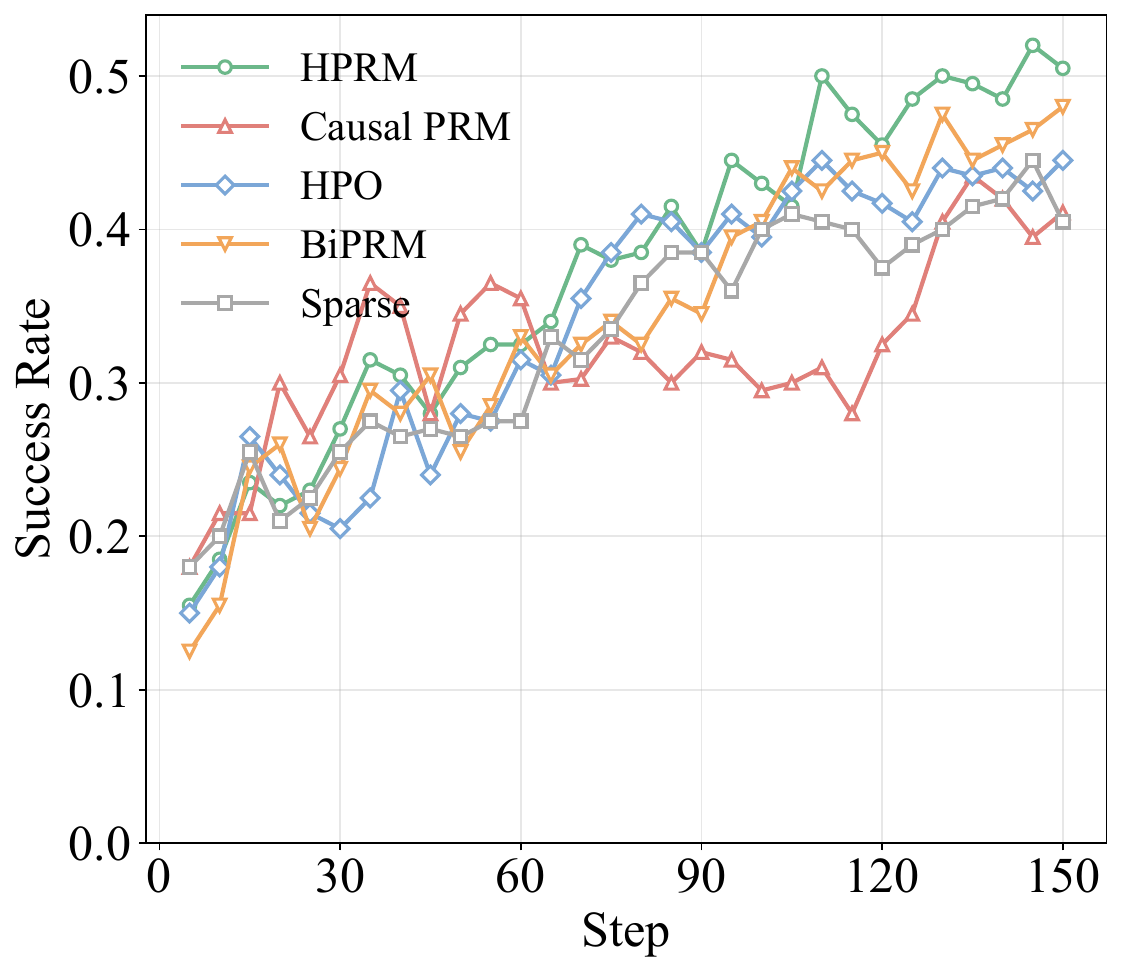}
        \caption{Qwen3-4B}
        \label{fig:sci_b}
    \end{subfigure}\hfill
    \begin{subfigure}[t]{0.24\columnwidth}
        \centering
        \includegraphics[width=\linewidth]{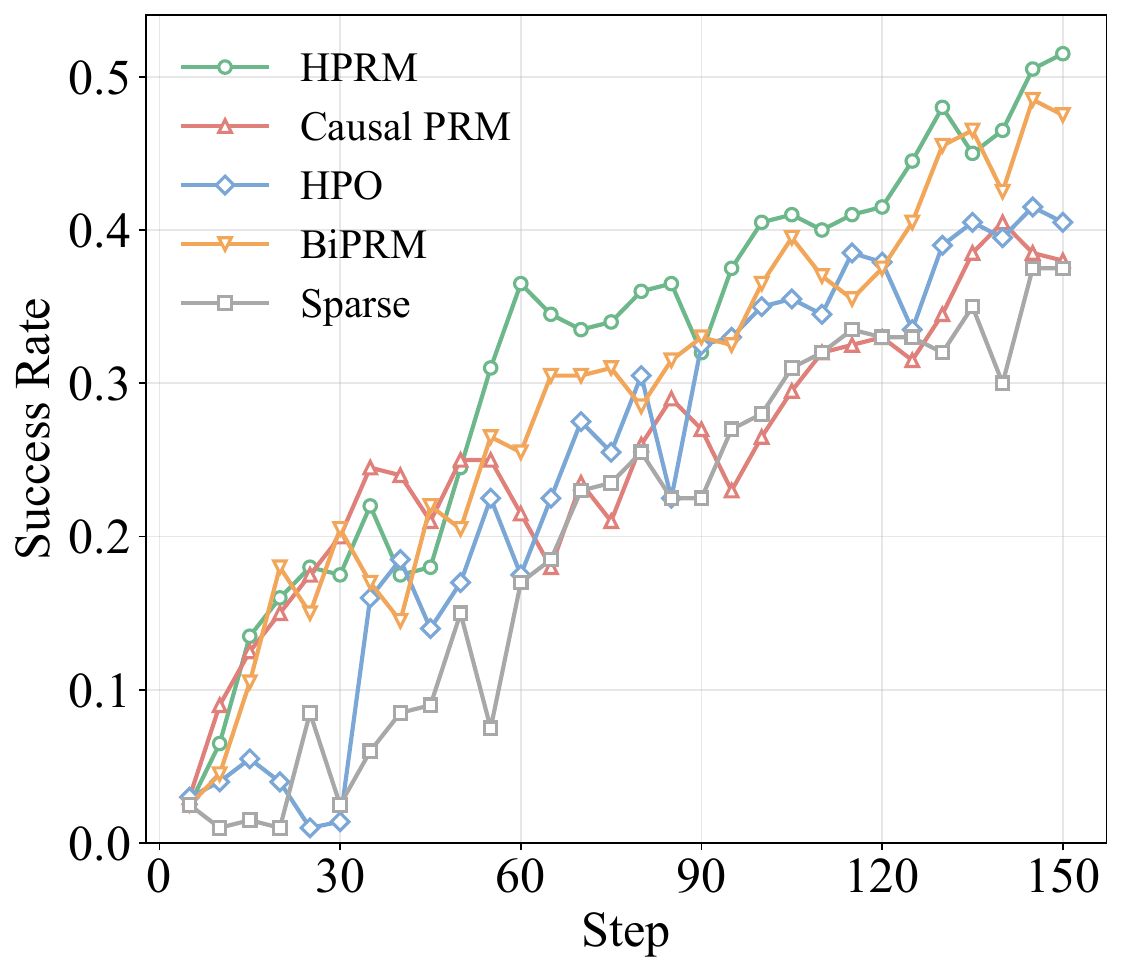}
        \caption{Qwen2.5-1.5B-Instruct}
        \label{fig:sci_c}
    \end{subfigure}\hfill
    \begin{subfigure}[t]{0.24\columnwidth}
        \centering
        \includegraphics[width=\linewidth]{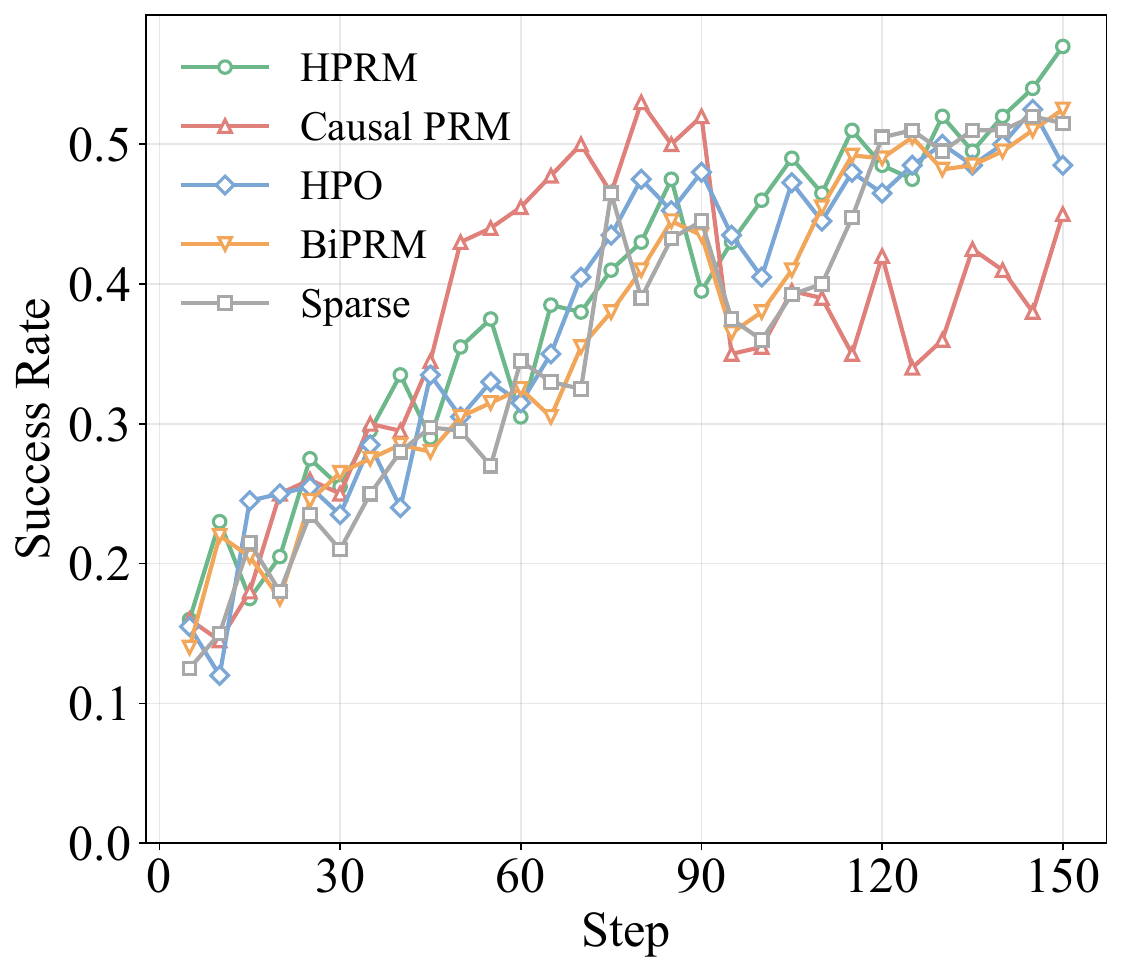}
        \caption{Qwen2.5-7B-Instruct}
        \label{fig:sci_d}
    \end{subfigure}
    \caption{Test success rate during RL training on ScienceWorld across different initial policies.}
    \label{fig:curves_sciworld}
\end{figure}

\begin{figure}[H]
    \centering
    \captionsetup[subfigure]{skip=1pt,justification=centering,singlelinecheck=false}
    \begin{subfigure}[t]{0.24\columnwidth}
        \centering
        \includegraphics[width=\linewidth]{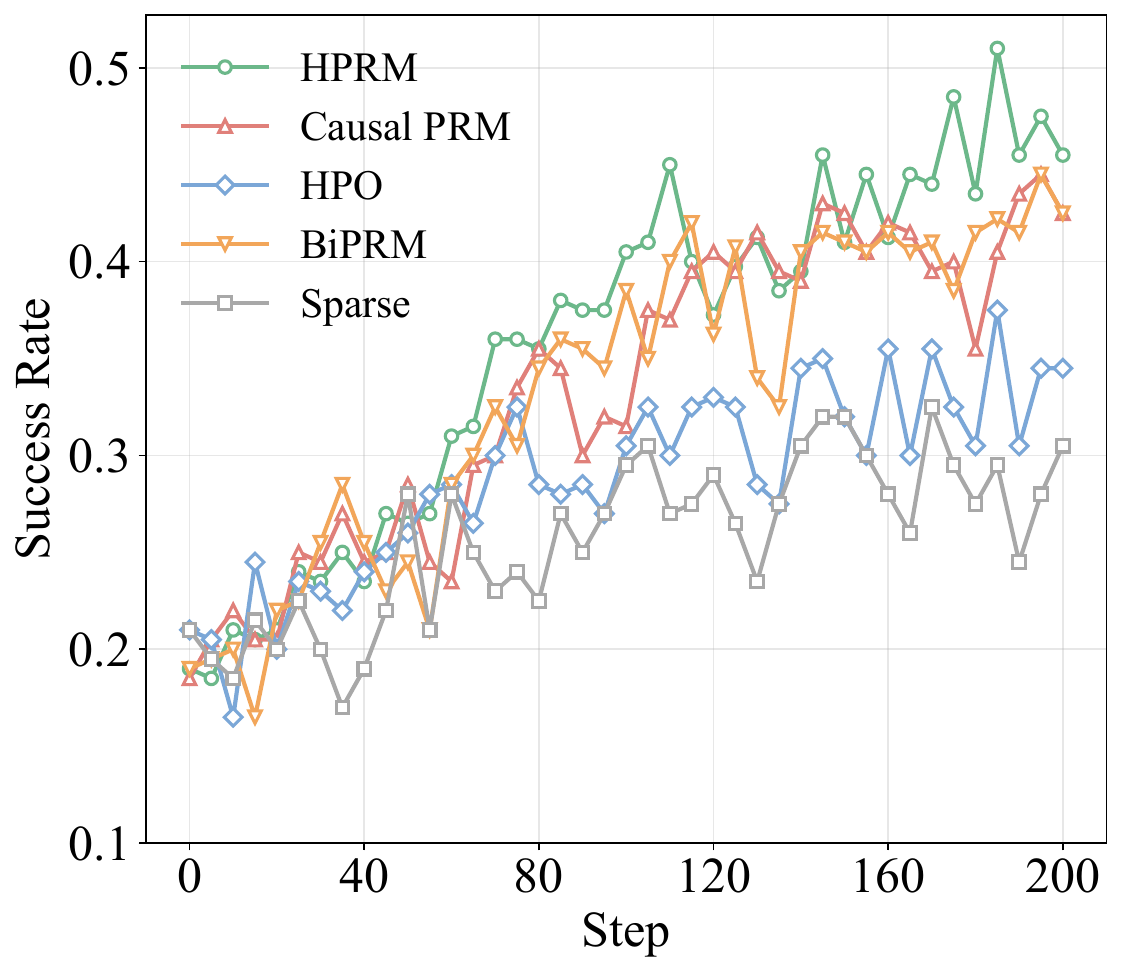}
        \caption{Qwen3-4B}
        \label{fig:term_a}
    \end{subfigure}%
    \hspace{0.015\columnwidth}%
    \begin{subfigure}[t]{0.24\columnwidth}
        \centering
        \includegraphics[width=\linewidth]{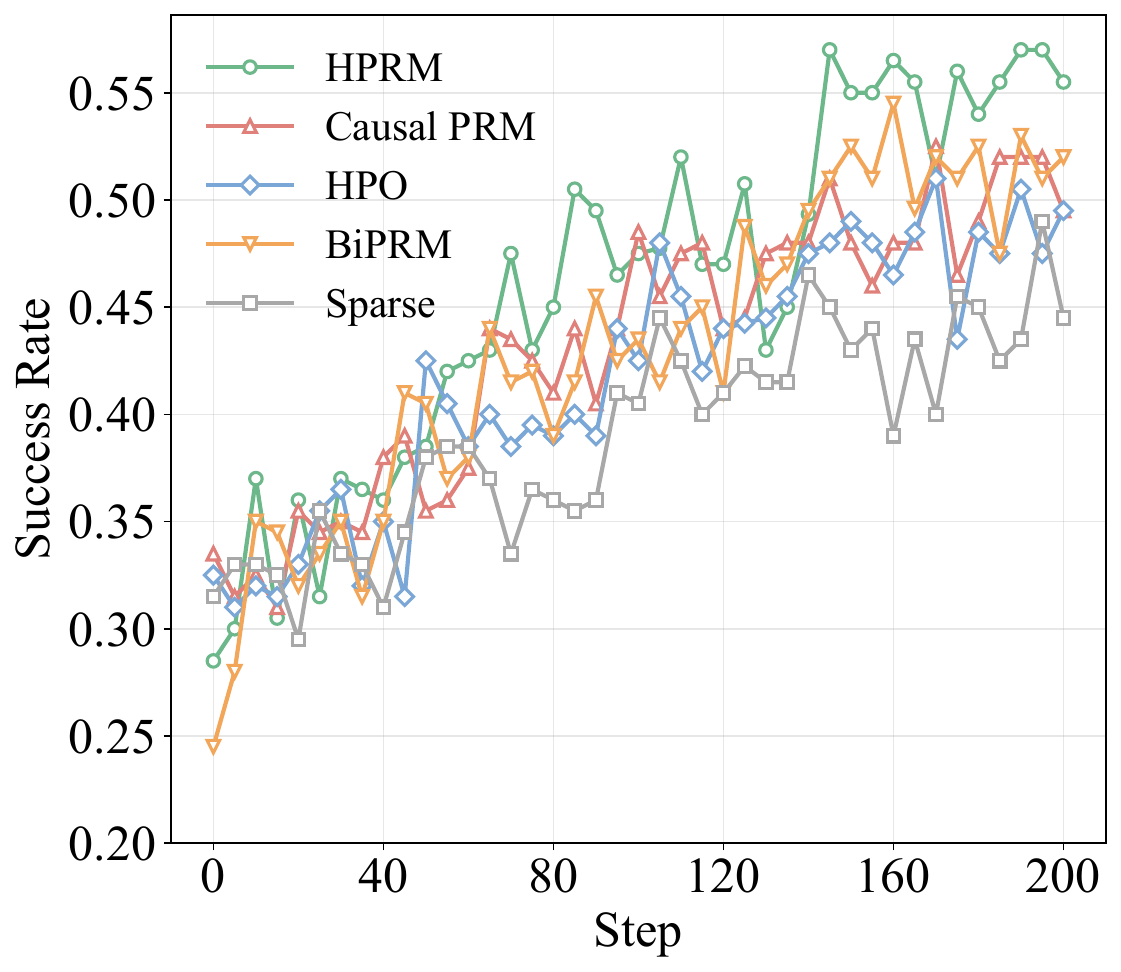}
        \caption{Qwen3-8B}
        \label{fig:term_b}
    \end{subfigure}%
    \hspace{0.015\columnwidth}%
    \begin{subfigure}[t]{0.24\columnwidth}
        \centering
        \includegraphics[width=\linewidth]{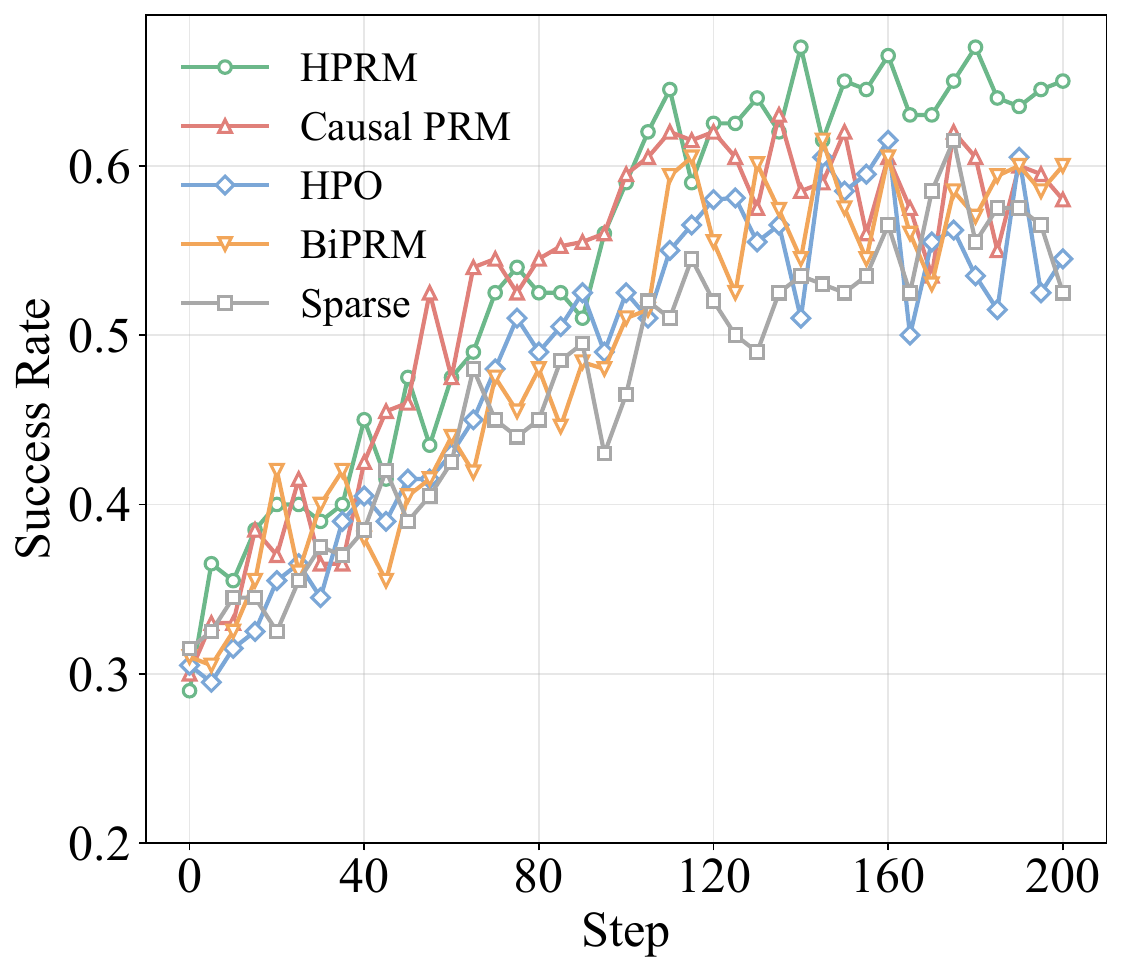}
        \caption{Qwen3-14B}
        \label{fig:term_c}
    \end{subfigure}
    \caption{Test success rate during RL training on Endless-Terminal across different initial policies.}
    \label{fig:curves_terminal}
\end{figure}

\autoref{fig:curves_alfworld}, \autoref{fig:curves_sciworld}, and \autoref{fig:curves_terminal} show the test success rate curves during RL training on each benchmark. Across all evaluated policies and benchmarks, \method~achieves higher final success rates than the other reward configurations.

\end{document}